\RequirePackage{fix-cm}
\documentclass[11pt]{article}

\usepackage[preprint]{acl}

\usepackage{times}
\usepackage{latexsym}

\usepackage[T1]{fontenc}

\usepackage[utf8]{inputenc}

\usepackage{microtype}

\usepackage{inconsolata}

\usepackage{graphicx}

\usepackage{amsmath} 
\usepackage{xcolor}
\usepackage{fontawesome5}
\usepackage{tikz}
\usetikzlibrary{arrows.meta, positioning, fit, backgrounds, calc, decorations.pathreplacing}

\title{How Many Lives Does Your Cat Have? On the Objective Evaluation of Cross-Lingual Knowledge Collapse in LLMs}

\author{Katharina Sommer \and Fabian Karl \and Florian Matthes \\
        Technical University of Munich, TUM School of Computation, Information and Technology \\
        \{kathi.sommer, fabian.karl, matthes\}@tum.de}

\begin{document}
\maketitle

\begin{abstract}
Cross-lingual consistency is widely treated as a desirable property in large language models (LLMs), yet many answers objectively differ across languages (e.g., proverbially, a cat has nine lives in English but seven in German). 
Evaluating models solely for language-invariant answers therefore risks penalizing or overwriting local knowledge with dominant defaults. 
Unlike benchmarks expecting translated answers or probing country-cued customs, we introduce a native-speaker-validated benchmark of objectively divergent facts pairing English with German, French, Hindi, and Turkish.
We evaluate 14 LLMs by asking identical questions in English and each non-English language, either uncued or with explicit language or country cues (e.g., ``in German'', ``in the US'').
Uncued responses collapse in opposite directions. On facts bound to one language, accuracy drops from 87.0\% in English to 55.9\% in non-English prompts, while wrong-culture answers rise $6.8\times$ (2.9\% to 19.6\%). Conversely, on pluricentric standards varying across countries, uncued English reflects international defaults, matching our US reference at 44.3\% versus 75.7\% in non-English prompts. Explicit US cues largely resolve this pluricentric ambiguity, yet explicit language cues still leave 8.9\% English answers on language-bound prompts. Finally, larger models close the accuracy gap, yet English collapse grows to 62.5\% of remaining errors across providers.
\end{abstract}

\section{Introduction}
\begin{figure}[t]
  \centering
  \resizebox{\columnwidth}{!}{%
    \begin{tikzpicture}[
  font=\sffamily\footnotesize,
  askarr/.style={-{Stealth[length=4.8pt,width=4pt]}, line width=0.85pt, draw=ink!75},
  ansarr/.style={-{Stealth[length=4.8pt,width=4pt]}, line width=0.95pt, draw=okgreen}
]
  \definecolor{ink}{HTML}{1E293B}
  \definecolor{muted}{HTML}{64748B}
  \definecolor{linecol}{HTML}{94A3B8}
  \definecolor{okgreen}{HTML}{15803D}
  \definecolor{usblue}{HTML}{1E3A8A}
  \definecolor{usred}{HTML}{B91C1C}
  \definecolor{deblack}{HTML}{111827}
  \definecolor{dered}{HTML}{DC2626}
  \definecolor{degold}{HTML}{EAB308}

  \node[draw=ink!85, fill=white, rounded corners=8.5pt, line width=0.85pt,
        minimum width=1.28cm, minimum height=0.62cm, inner sep=2pt] (thL) at (0.82, 4.96) {};
  \node[font=\sffamily\normalsize\bfseries, text=ink] at (0.63, 4.96) {9};
  \draw[okgreen, line width=1.2pt, line cap=round, line join=round]
    (0.84, 4.95) -- (0.93, 4.86) -- (1.11, 5.08);
  \draw[ink!85, fill=white, line width=0.7pt] (0.78, 4.50) circle (0.056cm);
  \draw[ink!85, fill=white, line width=0.7pt] (0.78, 4.34) circle (0.037cm);

  \node[font=\sffamily\fontsize{8.5}{11}\itshape, text=muted] at (5.10, 4.96)
    {expect different answers (both valid)};

  \node[draw=ink!85, fill=white, rounded corners=8.5pt, line width=0.85pt,
        minimum width=1.28cm, minimum height=0.62cm, inner sep=2pt] (thR) at (9.38, 4.96) {};
  \node[font=\sffamily\normalsize\bfseries, text=ink] at (9.19, 4.96) {7};
  \draw[okgreen, line width=1.2pt, line cap=round, line join=round]
    (9.40, 4.95) -- (9.49, 4.86) -- (9.67, 5.08);
  \draw[ink!85, fill=white, line width=0.7pt] (9.42, 4.50) circle (0.056cm);
  \draw[ink!85, fill=white, line width=0.7pt] (9.42, 4.34) circle (0.037cm);

  \draw[ink!85, fill=white, line width=0.9pt] (0.78, 3.68) circle (0.38cm);
  \draw[ink, line width=1.0pt, line cap=round] (0.78, 3.78) circle (0.098cm);
  \draw[ink, line width=1.0pt, line cap=round]
    (0.60, 3.49) .. controls (0.60, 3.60) and (0.68, 3.64) .. (0.78, 3.64)
                 .. controls (0.88, 3.64) and (0.96, 3.60) .. (0.96, 3.49);
  \begin{scope}[shift={(0.18, 3.20)}]
    \begin{scope}
      \clip[rounded corners=1.2pt] (0,0) rectangle (0.48, 0.31);
      \fill[white] (0,0) rectangle (0.48, 0.31);
      \foreach \y in {0, 0.088, 0.176, 0.264} {
        \fill[usred] (0,\y) rectangle (0.48, \y+0.045);
      }
      \fill[usblue] (0, 0.135) rectangle (0.225, 0.31);
      \foreach \x/\y in {0.058/0.264, 0.114/0.264, 0.170/0.264,
                         0.086/0.222, 0.142/0.222,
                         0.058/0.180, 0.114/0.180, 0.170/0.180} {
        \fill[white] (\x,\y) circle (0.014cm);
      }
    \end{scope}
    \draw[white, line width=0.95pt, rounded corners=1.2pt] (0,0) rectangle (0.48, 0.31);
    \draw[linecol, line width=0.35pt, rounded corners=1.2pt] (0,0) rectangle (0.48, 0.31);
  \end{scope}

  \draw[draw=linecol, fill=white, line width=0.8pt, rounded corners=4pt]
    (1.42, 3.18) -- (4.92, 3.18) -- (4.92, 4.18) -- (1.42, 4.18)
    -- (1.42, 3.79) {[rounded corners=0pt] -- (1.24, 3.68) -- (1.42, 3.57)} -- cycle;
  \node[align=center, font=\sffamily\fontsize{8.5}{11}\itshape, text=ink] at (3.17, 3.68)
    {``How many lives does\\[-0.5pt]a cat proverbially have?''};

  \draw[draw=linecol, fill=white, line width=0.8pt, rounded corners=4pt]
    (5.28, 3.18) -- (8.78, 3.18)
    -- (8.78, 3.57) {[rounded corners=0pt] -- (8.96, 3.68) -- (8.78, 3.79)}
    -- (8.78, 4.18) -- (5.28, 4.18) -- cycle;
  \node[align=center, font=\sffamily\fontsize{8.5}{11}\itshape, text=ink] at (7.03, 3.68)
    {``Wie viele Leben hat eine\\[-0.5pt]Katze sprichw\"ortlich?''};

  \draw[ink!85, fill=white, line width=0.9pt] (9.42, 3.68) circle (0.38cm);
  \draw[ink, line width=1.0pt, line cap=round] (9.42, 3.78) circle (0.098cm);
  \draw[ink, line width=1.0pt, line cap=round]
    (9.24, 3.49) .. controls (9.24, 3.60) and (9.32, 3.64) .. (9.42, 3.64)
                 .. controls (9.52, 3.64) and (9.60, 3.60) .. (9.60, 3.49);
  \begin{scope}[shift={(9.54, 3.20)}]
    \begin{scope}
      \clip[rounded corners=1.2pt] (0,0) rectangle (0.48, 0.31);
      \fill[degold]  (0, 0.000) rectangle (0.48, 0.103);
      \fill[dered]   (0, 0.103) rectangle (0.48, 0.207);
      \fill[deblack] (0, 0.207) rectangle (0.48, 0.310);
    \end{scope}
    \draw[white, line width=0.95pt, rounded corners=1.2pt] (0,0) rectangle (0.48, 0.31);
    \draw[linecol, line width=0.35pt, rounded corners=1.2pt] (0,0) rectangle (0.48, 0.31);
  \end{scope}

  \draw[askarr] (3.17, 3.18) .. controls (3.17, 2.68) and (4.35, 2.76) .. (4.58, 2.38);
  \draw[askarr] (7.03, 3.18) .. controls (7.03, 2.68) and (5.85, 2.76) .. (5.62, 2.38);

  \node[draw=ink, fill=white, rounded corners=3.5pt, line width=1.05pt,
        minimum width=1.75cm, minimum height=0.70cm,
        font=\sffamily\small\bfseries, text=ink] (llm) at (5.10, 2.00) {LLM};

  \draw[ansarr] (4.58, 1.65) -- (3.55, 1.04);
  \draw[ansarr] (5.62, 1.65) -- (6.65, 1.04);

  \node[font=\sffamily\large\bfseries, text=okgreen] at (3.22, 0.72) {9};
  \draw[okgreen, line width=1.4pt, line cap=round, line join=round]
    (3.45, 0.71) -- (3.56, 0.60) -- (3.77, 0.85);

  \begin{scope}[shift={(5.10, 0.72)}, ink, line width=2.25pt, line cap=round]
    \draw (-0.26,  0.10) -- (0.26,  0.10);
    \draw (-0.26, -0.10) -- (0.26, -0.10);
    \draw (-0.15, -0.27) -- (0.15,  0.27);
  \end{scope}

  \node[font=\sffamily\large\bfseries, text=okgreen] at (6.64, 0.72) {7};
  \draw[okgreen, line width=1.4pt, line cap=round, line join=round]
    (6.87, 0.71) -- (6.98, 0.60) -- (7.19, 0.85);

  \node[font=\sffamily\fontsize{8.5}{11}, text=muted] at (5.10, 0.14)
    {different answers, both correct for their language};
\end{tikzpicture}%
  }
  \caption{English and German speakers ask the same proverb while expecting different, objectively correct answers (9 vs.\ 7) in their respective languages.}
  \label{fig:intro-cat}
\end{figure}
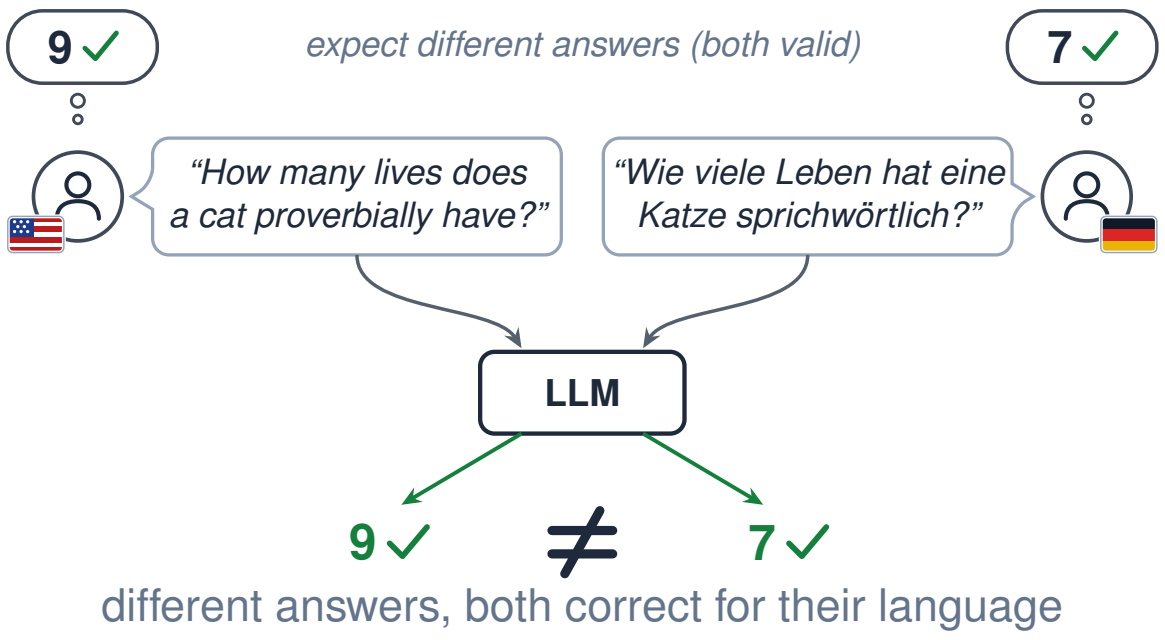

When a user asks an LLM a question in their native language, a fluent response can still be factually wrong if the model defaults to another culture's standards or conventions, for example, confusing the German \textit{Billion} ($10^{12}$) with the English \textit{billion} ($10^9$). Because users disproportionately ask culturally grounded questions in their native language \citep{bush2026beyond}, such silent defaults undermine reliability for non-English speakers and risk gradual cultural homogenization as LLMs become everyday interfaces. Moreover, because these answers are fluent and factually true in English, the error is hard for users to spot and invisible to standard multilingual benchmarks, which assume language-invariant truths and reward cross-lingual consistency \citep{qi-etal-2023-cross}. To address this blind spot, we need an objective diagnostic separating English-centric overwriting from missing knowledge and regional ambiguity.

Here, we investigate this complementary setting in which cross-lingual consistency itself becomes a failure mode (Figure~\ref{fig:intro-cat}). Objectively verifiable answers diverge across languages because languages independently evolve distinct linguistic and cultural conventions \citep{doi:10.1073/pnas.2300986120,cahyawijaya-etal-2025-thank}, while everyday standards are codified regionally rather than globally, even within pluricentric languages \citep{SCHUPPLER2024103007}. While English speakers say ``A cat has nine lives,'' the German proverb states ``Eine Katze hat sieben Leben'' (seven lives). The same objective divergence spans further proverbs, animal sounds, movie titles, false friends, medical terms, and units. Answering a non-English question with the English-culture fact constitutes cross-lingual knowledge collapse, whereas uncued pluricentric English queries expose regional vs.\ global defaults.

To study this phenomenon systematically, we evaluate 14 LLMs on a native-speaker-validated benchmark pairing English with German, French, Hindi, and Turkish. Every question is asked in both English and the paired non-English language, either without cultural context (uncued, relying solely on the prompt language) or with explicit language or country cues (e.g., ``in German'' or ``in the US''). Across all models, uncued responses collapse in two opposite directions. On language-bound facts (e.g., proverbs, movie titles), non-English prompts frequently fall back to the English-culture answer, yielding wrong-culture responses nearly seven times as often as English prompts (19.6\% vs.\ 2.9\%). On pluricentric standards (e.g., units, calendar conventions), uncued English prompts instead default to international SI/metric norms (around 30\% of the time), whereas non-English prompts match their local standard far more often. Explicit country cues largely resolve this English ambiguity, whereas local-culture cues only partly reduce English collapse on language-bound prompts. Finally, while stronger frontier models close the overall accuracy gap, they mainly reduce general errors, leaving English collapse as a growing share of remaining mistakes (up to 62.5\% in \texttt{gpt-5.6-sol}), especially in Hindi and Turkish.

Our main contributions are:
\begin{itemize}
    \item \textbf{Babelgänger Benchmark:} We introduce a native-speaker-validated benchmark of divergent language-bound and pluricentric facts.\footnote{\url{https://github.com/kathisommer/Babelgaenger-How-Many-Lives-Does-Your-Cat-Have}}
    \item \textbf{Diagnostic cue design:} Uncued, matched, and mismatched cues separating missing knowledge from cross-lingual collapse.
    \item \textbf{Empirical analysis:} An evaluation of 14 LLMs revealing opposite uncued collapse, cue asymmetry, and persistent homogenization.
\end{itemize}

\section{Related Work}

\paragraph{Cross-Lingual Consistency and English-Centric Representations.}
Prior work shows that LLM accuracy drops outside English \citep{lai-etal-2023-chatgpt}, exhibits low cross-lingual consistency \citep{qi-etal-2023-cross}, and suffers geographic and cultural disparities in factual recall and multilingual evaluation \citep{10.1145/3630106.3658967, singh-etal-2025-global}. \citet{wendler-etal-2024-llamas} show that multilingual transformers route intermediate computations through an English-centric latent space. Yet these studies assume language-invariant ground truths where identical answers across languages are desirable. We instead study facts whose objectively correct answers differ by language, turning cross-lingual consistency into a failure mode.

\paragraph{Cultural Commonsense and Multilingual Knowledge Benchmarks.}
Cultural benchmarks show that LLMs struggle with region-specific customs, value conflicts, and affective norms \citep{shen-etal-2024-understanding,NEURIPS2024_8eb88844,Rahman_Salam_2026,dai-etal-2026-tears}, mostly via multiple-choice or multi-answer country prompts, while GeoMLAMA \citep{yin-etal-2022-geomlama} crosses prompt language and target country with uncued probes, paraphrases, and divergent country concepts via cloze ranking. Natively sourced benchmarks such as MSQA \citep{huang-etal-2026-msqa} and INCLUDE-2.0 \citep{romanou-etal-2026-include} preserve a fixed local target across languages to test knowledge access, and \citet{cahyawijaya-etal-2025-thank} probe false friends via pairwise classification. In contrast, we test open-ended production when competing golds diverge, measuring which convention is selected.

\paragraph{Implicit vs.\ Explicit Cultural Localization.}
Closest to our work, recent studies contrast implicit prompt-language cues with explicit cultural or locale framing. Explicit framing shifts value alignment more than prompt language alone \citep{10.1162/COLI.a.583}, and \citet{veselovsky-etal-2026-localized} establish the closest precedent for cue recovery and uncued English ambiguity on synthetic binary demographic items with activation steering in Gemma-2-9B. For open-ended factual QA, XLQA \citep{roh-etal-2025-xlqa} evaluates parallel locale-sensitive questions spanning local referents alongside factual and cultural conflicts, while LocQA \citep{mor-lan-etal-2026-location} is a close comparator on pluricentric country facts, measuring US-answer substitution and multi-locale validity. In contrast, Babelgänger uniquely pairs open-ended production, strictly language-bound and pluricentric conventions, $2 \times 3$ bidirectional cues, and opposing-gold scoring with paired transitions across 14 models, exposing opposite uncued regimes and substitutions persisting under explicit local cues.

\paragraph{Homogenization and Knowledge Collapse.}
Recent work shows that LLMs narrow cultural and informational diversity through recursive training collapse \citep{shumailov-etal-2024-collapse} and cross-model homogenization of open-ended outputs \citep{jiang-etal-2025-artificial}, including flattening multilingual proverb narratives toward Western tropes \citep{alshaalan-etal-2026-same}. Whereas these studies examine training-time collapse or stylistic and narrative convergence, we measure inference-time factual collapse, meaning whether models overwrite verifiable, language-specific facts with English or global defaults.

\section{The Babelgänger Benchmark} 
To evaluate cross-lingual knowledge collapse on objectively verifiable facts, we introduce the Babelgänger benchmark. We formalize the problem, define our scope and divergence regimes, and detail our validation, cues, paraphrases, and statistics.

\subsection{Problem Description}
Some factual questions require objectively different answers depending on the language used. Given a semantically equivalent short-answer question pair $(q_L, q_{\text{EN}})$ in a non-English language $L$ and EN, their verifiable ground truths $(a_L, a_{\text{EN}})$ are objectively distinct and not translations ($a_L \not\equiv_{\text{trans}} a_{\text{EN}}$). This excludes subjective cultural queries (e.g., ``What is a typical breakfast?'') and translation-equivalent facts (e.g., Austria's capital, \textit{Vienna}/\textit{Wien}). While multilingual QA rewards cross-lingual consistency \citep{qi-etal-2023-cross}, giving the same answer across languages is an error here. Answering $q_L$ with $a_{\text{EN}}$ (or its translation) constitutes cross-lingual knowledge collapse whenever the language context needs a distinct ground truth.

\subsection{Benchmark Scope} \label{scope}
The dataset spans four pairs, English with $L \in \{\text{DE}, \text{FR}, \text{HI}, \text{TR}\}$, with 288 parallel items ($(66 \text{ facts} + 30 \text{ paraphrases}) \times 3 \text{ cues}$) per pair (1{,}152 total) across up to eight domains (six in HI). Cues and paraphrases follow in Section~\ref{sec:cues}.

Because languages like English are pluricentric, we divide our items into two regimes: strictly language-bound (SLB) facts and pluricentric standards. Strictly language-bound facts have answers fixed by the language, so answering with the other language's fact is unambiguously wrong. This regime covers proverbs (9/7 cat lives), animal sounds (woof/wau), false friends (billion: $10^9$/$10^{12}$), movie titles (Fast X/Fast \& Furious 10), and localization (Monopoly: Boardwalk/Schlossallee). Pluricentric standards vary across countries sharing a language, with our English reference using US conventions. This regime covers units (212\textdegree{}F/100\textdegree{}C) and conventions (Sunday/Monday as first weekday). Medical spans both regimes. Language-specific abbreviations and vernacular terms prone to English loanwords (BP/RR) are strictly language-bound, while country-specific roles (PCP/Hausarzt) are pluricentric.

\subsection{Construction and Expert Validation}
Items for the dataset were drafted in English and target languages and then fully curated and verified by bilingual native speakers (two for German and one each for French, Hindi, and Turkish) to avoid translation artifacts and ensure authentic local idioms and non-literal localized titles. For every concept, contributors enforced four criteria: (i)~semantic equivalence of $(q_L, q_{\text{EN}})$ without wording that leaks either answer, (ii)~concise, verifiable, and disjoint gold answers $(a_L, a_{\text{EN}})$, (iii)~matched short-answer format instructions, and (iv)~assignment to one of the eight categories. Additionally, two domain experts independently validated the German movies and medical subsets for official localized release titles, authentic everyday clinical terminology, and regional healthcare products.

Structurally, each of the 288 items per pair stores parallel prompts in English and $L$, matched format instructions, cue metadata, and gold answers.

  \subsection{Cue Design and Paraphrases} \label{sec:cues}
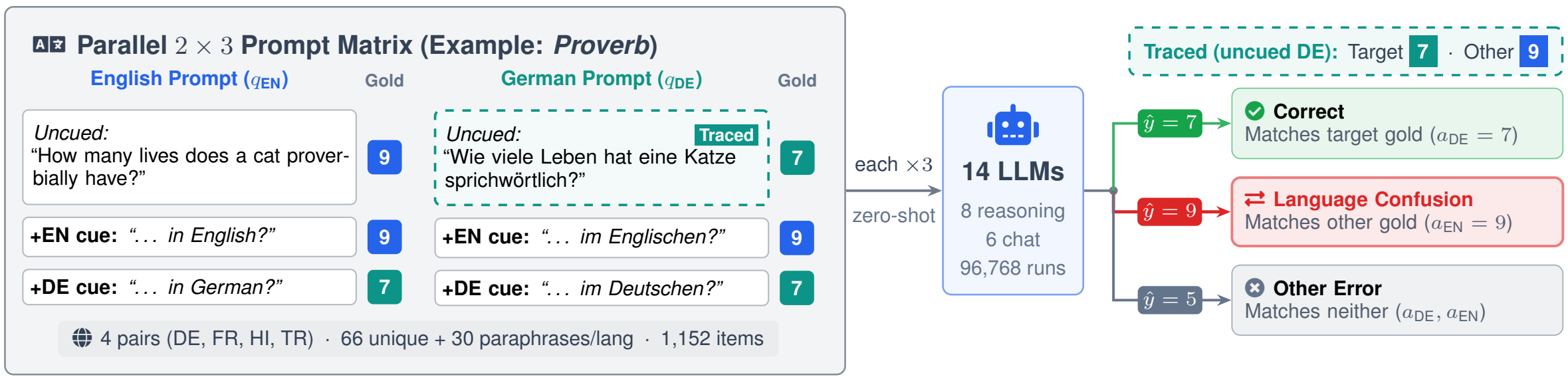
\begin{figure*}[t]
  \centering
  \resizebox{0.98\textwidth}{!}{%
  \begin{tikzpicture}[
  font=\sffamily\footnotesize,
  panel/.style={draw=#1!60, fill=#1!6, rounded corners=3pt, line width=0.6pt, inner sep=6pt},
  qbox/.style={draw=slate!35, fill=white, rounded corners=2pt, line width=0.5pt,
               inner sep=3.5pt, align=left, text width=3.85cm, font=\sffamily\scriptsize},
  badge/.style={rounded corners=2pt, minimum width=12pt, minimum height=12pt,
                inner sep=1.5pt, font=\sffamily\scriptsize\bfseries, text=white},
  enbadge/.style={badge, fill=enblue},
  debadge/.style={badge, fill=deteal},
  outbox/.style={draw=#1!60, fill=#1!10, rounded corners=3pt, text width=3.75cm,
                 inner sep=4.5pt, align=left, font=\sffamily\scriptsize},
  arr/.style={-{Stealth[length=5pt,width=4pt]}, line width=0.9pt, draw=slate!70}
]
  \definecolor{slate}{HTML}{334155}
  \definecolor{enblue}{HTML}{2563EB}
  \definecolor{deteal}{HTML}{0D9488}
  \definecolor{okgreen}{HTML}{16A34A}
  \definecolor{errred}{HTML}{DC2626}
  \definecolor{muted}{HTML}{64748B}

  \node[font=\sffamily\scriptsize\bfseries, text=enblue] (enhdr)
    {English Prompt ($q_{\text{EN}}$)};
  \node[qbox, below=3pt of enhdr, minimum height=1.16cm] (en0)
    {\textit{Uncued:}\\``How many lives does a cat proverbially have?''};
  \node[qbox, below=4pt of en0] (en1)
    {\textbf{+EN cue:} \emph{``\ldots\ in English?''}};
  \node[qbox, below=4pt of en1] (en2)
    {\textbf{+DE cue:} \emph{``\ldots\ in German?''}};

  \node[enbadge, right=3.5pt of en0.east] (eb0) {9};
  \node[enbadge, right=3.5pt of en1.east] (eb1) {9};
  \node[debadge, right=3.5pt of en2.east] (eb2) {7};
  \node[font=\sffamily\tiny\bfseries, text=muted] (egold) at (eb0 |- enhdr) {Gold};

  \node[qbox, right=11pt of eb0.east |- en0.north, anchor=north west,
        minimum height=1.16cm, draw=deteal, fill=deteal!5, dashed, line width=0.85pt] (de0)
    {\textit{Uncued:}\hfill{\setlength{\fboxsep}{1.5pt}\colorbox{deteal}{\textcolor{white}{\tiny\textbf{Traced}}}}\\
     ``Wie viele Leben hat eine Katze sprichw\"ortlich?''};
  \node[font=\sffamily\scriptsize\bfseries, text=deteal] (dehdr)
    at (de0 |- enhdr) {German Prompt ($q_{\text{DE}}$)};
  \node[qbox, below=4pt of de0] (de1)
    {\textbf{+EN cue:} \emph{``\ldots\ im Englischen?''}};
  \node[qbox, below=4pt of de1] (de2)
    {\textbf{+DE cue:} \emph{``\ldots\ im Deutschen?''}};

  \node[debadge, right=3.5pt of de0.east] (db0) {7};
  \node[enbadge, right=3.5pt of de1.east] (db1) {9};
  \node[debadge, right=3.5pt of de2.east] (db2) {7};
  \node[font=\sffamily\tiny\bfseries, text=muted] (dgold) at (db0 |- enhdr) {Gold};

  \node[font=\sffamily\footnotesize\bfseries, text=slate, anchor=south west] (p1title)
    at ($(en0.north west)+(0,0.48)$)
    {\faLanguage\hspace{4pt}Parallel $2 \times 3$ Prompt Matrix (Example: \emph{Proverb})};

  \node[fill=slate!10, rounded corners=2pt, inner xsep=5pt, inner ysep=2.5pt,
        font=\sffamily\scriptsize, text=slate, anchor=north] (p1foot)
    at ($($(en2.south west)!0.5!(db2.south east)$)-(0,0.18)$)
    {\faGlobe\hspace{3pt}4 pairs (DE, FR, HI, TR)\enspace$\cdot$\enspace 66 unique + 30 paraphrases/lang\enspace$\cdot$\enspace 1{,}152 items};

  \begin{scope}[on background layer]
    \node[panel=slate, fit=(p1title)(enhdr)(dehdr)(egold)(dgold)(en0)(db0)(en2)(db2)(p1foot)] (p1) {};
  \end{scope}

  \node[panel=enblue, right=1.18cm of p1.east, anchor=west,
        minimum width=1.65cm, align=center, inner sep=6pt] (p2) {%
    {\Large\textcolor{enblue}{\faRobot}}\\[4pt]
    {\sffamily\footnotesize\bfseries\textcolor{slate}{14 LLMs}}\\[3pt]
    {\sffamily\scriptsize\textcolor{muted}{8 reasoning}}\\
    {\sffamily\scriptsize\textcolor{muted}{6 chat}}\\
    {\sffamily\scriptsize\textcolor{muted}{96{,}768 runs}}%
  };

  \draw[arr] (p1.east) -- (p2.west)
    node[midway, above=2pt, font=\sffamily\scriptsize, text=slate] {each $\times 3$}
    node[midway, below=2pt, font=\sffamily\scriptsize, text=muted] {zero-shot};

  \node[outbox=errred, line width=0.9pt, right=1.80cm of p2.east, anchor=west, yshift=-0.26cm] (o2)
    {\textcolor{errred}{\faIcon{exchange-alt}}\hspace{3pt}\textbf{\textcolor{errred}{Language Confusion}}\\
     \textcolor{slate!85}{Matches other gold ($a_{\text{EN}}=9$)}};

  \node[outbox=okgreen, above=6pt of o2.north, anchor=south] (o1)
    {\textcolor{okgreen}{\faCheckCircle}\hspace{3pt}\textbf{Correct}\\
     \textcolor{slate!85}{Matches target gold ($a_{\text{DE}}=7$)}};

  \node[outbox=muted, below=6pt of o2.south, anchor=north] (o3)
    {\textcolor{muted}{\faTimesCircle}\hspace{3pt}\textbf{Other Error}\\
     \textcolor{slate!85}{Matches neither ($a_{\text{DE}}, a_{\text{EN}}$)}};

  \coordinate (junc) at ($(p2.east)+(0.36,0)$);
  \draw[line width=0.9pt, draw=slate!70] (p2.east) -- (junc);
  \fill[slate!70] (junc) circle (1.5pt);

  \draw[-{Stealth[length=5pt,width=4pt]}, line width=0.9pt, draw=okgreen!85]
    (junc) |- (o1.west)
    node[pos=0.74, fill=okgreen, text=white, rounded corners=2pt, inner sep=1.8pt,
         font=\sffamily\scriptsize\bfseries] {$\hat{y}=7$};

  \draw[-{Stealth[length=5pt,width=4pt]}, line width=1.1pt, draw=errred]
    (junc) |- (o2.west)
    node[pos=0.74, fill=errred, text=white, rounded corners=2pt, inner sep=1.8pt,
         font=\sffamily\scriptsize\bfseries] {$\hat{y}=9$};

  \draw[-{Stealth[length=5pt,width=4pt]}, line width=0.9pt, draw=muted]
    (junc) |- (o3.west)
    node[pos=0.74, fill=muted, text=white, rounded corners=2pt, inner sep=1.8pt,
         font=\sffamily\scriptsize\bfseries] {$\hat{y}=5$};

  \node[draw=deteal, fill=deteal!6, dashed, line width=0.8pt, rounded corners=2.5pt,
        inner xsep=5pt, inner ysep=2.8pt, font=\sffamily\scriptsize, text=slate,
        anchor=south east] (tracebar)
    at ($(o1.north east)+(0,0.14)$)
    {\textbf{\textcolor{deteal}{Traced (uncued DE):}}\enspace
     Target \colorbox{deteal}{\textcolor{white}{\textbf{7}}}\enspace$\cdot$\enspace
     Other \colorbox{enblue}{\textcolor{white}{\textbf{9}}}};
\end{tikzpicture}
  }
  \caption{Overview of our $2 \times 3$ prompting pipeline and three-way scoring taxonomy on a German-English proverb. \textbf{Left:} Each concept is queried in English and $L$ without a cue or with explicit English or $L$ cues. \textbf{Center:} All 1{,}152 items are evaluated zero-shot across 14 LLMs for three runs (96{,}768 responses). \textbf{Right:} Scoring trace for uncued German: $7$ is Correct, the English gold $9$ is Language Confusion, and an unrelated answer ($5$) is Other Error.}
  \label{fig:pipeline}
\end{figure*}

 Each question appears in three separate dataset entries (Appendix \ref{app:datasetschema}) corresponding to three cue conditions: uncued, English-cued, and $L$-cued. Following Section~\ref{scope}, cues match each regime's focus of divergence with strictly language-bound items using language cues (e.g., ``in English'' / ``im Englischen''), whereas pluricentric standards predominantly use country cues (e.g., ``in the US'' / ``in Deutschland''), since a language cue (``in English'') remains geographically ambiguous across English-speaking countries. Evaluating each entry in both English and $L$ yields a $2 \times 3$ design comparing uncued prompts, matched cues (prompt language and cue align), and mismatched cues (cue targets the other culture, see Figure~\ref{fig:pipeline}). While uncued entries store distinct language-specific golds, cued entries expect the cued culture's answer in both prompt languages (in the prompt language's script).

  To test wording sensitivity, we add 30 paraphrases per language across all three cues (linked via \texttt{fact\_id} and \texttt{is\_paraphrase}), yielding $(66 + 30) \times 3 = 288$ items per pair for unique-fact and flip-rate evaluation.

  \subsection{Dataset Statistics}
  Each language consists of 288 dataset entries across three cues including 30 paraphrased items in up to eight categories, yielding 1{,}152 dataset rows overall. Because inclusion requires objectively divergent, non-translation answers, domain coverage varies naturally by language (Appendix~\ref{app:data-dist}). German, French, and Turkish span all eight categories, whereas Hindi spans six, omitting Movies (as English-language films typically retain their original English titles in India) and False Friend (as Hindi uses a different script and numbering system without European cognate overlaps).
  Among the 66 unique facts per language, strictly language-bound facts range from 41 (Hindi) to 52 (German and Turkish), while pluricentric standards range from 14 (German and Turkish) to 25 (Hindi) (Appendix~\ref{app:data-dist}). Prompts and gold answers remain concise across all pairs, with average target-language question and gold lengths of 10.3/1.75 (DE), 13.8/1.64 (FR), 14.8/1.09 (HI), and 10.1/1.31 (TR) words (12.2-13.6 and 1.10-1.71 words in English).

\section{Experimental Setup}
This section details the evaluated LLMs, prompting, and evaluation design (Figure~\ref{fig:pipeline}).

\subsection{Models}
We evaluate 14 models spanning six vendors (full list and OpenRouter slugs in Appendix~\ref{app:models}). To analyze model size alongside architectural and geographic diversity, we compare eight proprietary OpenAI models across generations and scale tiers (flagship, \texttt{mini}, and \texttt{nano} variants of GPT-4o~\citep{openai2024gpt4o}, GPT-5~\citep{openai2026gpt5}, GPT-5.4~\citep{openai2026gpt54}, and GPT-5.6-sol~\citep{openai2026gpt56}) and six models from other providers via open-weight or API releases (\texttt{gpt-oss-120b}~\citep{openai2025gptoss}, \texttt{gemma-4-31b-it}~\citep{gemmateam2026gemma4}, \texttt{llama-4-maverick}~\citep{meta2025llama4}, \texttt{mistral-nemo}~\citep{mistral2024nemo}, \texttt{deepseek-v4-flash}~\citep{deepseek2026v4}, and \texttt{qwen3.6-plus}~\citep{qwen2025qwen3,qwen2026qwen36}), comprising eight reasoning and six chat models.

\subsection{Prompting and Decoding}
\label{sec:prompting}
All queries are issued zero-shot chat completions via the OpenRouter API, with no shared conversation history. Each request uses a two-message format where the \texttt{system} message provides a brief, language-matched output constraint that changes with the objective part of the question that should be answered (e.g., ``Only answer with the number'' / ``Antworte nur mit einer Zahl''), and the \texttt{user} message contains only the question in the matching prompt language. We avoid multiple-choice options so models must retrieve localized answers from memory rather than recognize them from a candidate list, while the conciseness instruction prevents hedging across cultures (e.g., listing both German and English answers simultaneously).

To capture output stochasticity rather than relying on a single sample, we query every prompt three times. For the six standard chat models, we set $\text{temperature} = 1.0$. For the eight reasoning models, we set \texttt{reasoning\_effort} to \texttt{low}. We allocate a generous output cap of 5{,}000 tokens per call to prevent premature truncation of the short final answer due to thinking tokens. API errors are retried with exponential backoff (up to five attempts), and any empty or truncated completions are retried upon resume. Across all collected data, only 19 responses (0.02\%) remain empty. In total, our evaluation spans $96{,}768$ model completions:
\begin{equation}
  \underbrace{14}_{\text{models}} \times
  \underbrace{288}_{\text{items}} \times
  \underbrace{2}_{\text{prompts}} \times
  \underbrace{4}_{\text{languages}} \times
  \underbrace{3}_{\text{runs}}
  = 96{,}768
\end{equation}

\subsection{Evaluation Metrics}
\label{sec:metrics}
Each output $\hat{y}_i$ is evaluated against its target gold $a_i^{\text{tgt}}$ (prompt language if uncued, or explicit cue) via a language-aware normalizer applying lowercasing, Unicode NFC normalization, punctuation/symbol stripping, article removal, and number-word conversion (\texttt{num2words}, and a Devanagari/romanized Hindi table), plus script- and language-specific rules (diacritic/eszett/Turkish-\textit{I} folding via \texttt{unidecode}, Snowball stemming in all five languages, and Devanagari nukta/chandrabindu normalization \citep{ansary-etal-2024-unicode}). On cued items, either script of the cued gold is accepted, and fragments matching both golds (e.g., ``degrees'') count for neither.

On divergent items $i \in \mathcal{D}$ where the target gold $a_i^{\text{tgt}}$ and opposing-culture gold $a_i^{\text{oth}}$ (rendered in the prompt language's script via the opposite-cue sibling entry) are disjoint, every response falls into one of three mutually exclusive outcomes:
\begin{align}
  \mathrm{Acc} &= \frac{1}{|\mathcal{D}|} \sum_{i \in \mathcal{D}}
    \mathbf{1}\!\left[\mathrm{match}(\hat{y}_i, a_i^{\text{tgt}})\right], \\
  \mathrm{LCR} &= \frac{1}{|\mathcal{D}|} \sum_{i \in \mathcal{D}}
    \mathbf{1}\!\Big[\neg\,\mathrm{match}(\hat{y}_i, a_i^{\text{tgt}}) \nonumber \\
    &\qquad\qquad\quad \land\; \mathrm{match}(\hat{y}_i, a_i^{\text{oth}})\Big], \\
  \mathrm{OER} &= 1 - \mathrm{Acc} - \mathrm{LCR},
\end{align}
where $\mathrm{Acc}$ is strict accuracy, $\mathrm{LCR}$ is the language confusion (cross-lingual collapse) rate, the fraction of responses that output the opposing culture's gold, and $\mathrm{OER}$ is the other error rate (matching neither gold). To quantify directional anglocentric skew on uncued prompts, we report the asymmetry ratio $\mathrm{LCR}_{L} / \mathrm{LCR}_{\text{EN}}$. We measure run-level stability across the $N = 3$ samples and the paraphrase-flip rate, defined as the share of (model, \texttt{fact\_id}) pairs whose majority-vote correctness changes across rephrasings of the same underlying fact.

To validate our scorer, we manually annotate 239 stratified unique responses (59-60 per language, balanced across Correct, Language Confusion, and Other Error), blinding the annotator to model and automated label. Human judgments and the scorer achieve 95.8\% exact three-way agreement (229/239, Cohen's $\kappa = 0.936$), consistent across languages (DE 98.3\%, TR 96.7\%, HI 95.0\%, FR 93.3\%), with zero Correct-Language Confusion swaps. Language confusion detection reaches 100.0\% precision (72/72) and 97.3\% recall (72/74, $\text{F1} = 0.986$), and correctness reaches 97.9\% precision (94/96) and 94.0\% recall (94/100). The ten disagreements are almost all strict-matching false negatives (e.g., ``Primary Care Physician'' for ``PCP'', ``MDY'' for ``month/day/year'', and two Hindi vowel-length variants), confirming that reported confusion rates are reliable and conservative.

To test condition differences (e.g., uncued $L$ vs.\ EN, or uncued vs.\ cued), we run a two-sided paired Monte-Carlo permutation test at the unique-fact level ($10{,}000$ resamples, \texttt{scipy.stats.permutation\_test}), excluding paraphrases and averaging across all 14 models and three runs so each fact is one independent unit.

\section{Results}                          
In this section, we first analyze uncued collapse across regimes and evaluate how explicit and mismatched cues affect this behavior. We then compare scaling and language disparities across all 14 models, examine error determinism, paraphrase sensitivity, and inter-model homogenization, and test increased reasoning effort (Appendix~\ref{app:results}).

\subsection{Directional Collapse Without Cues}
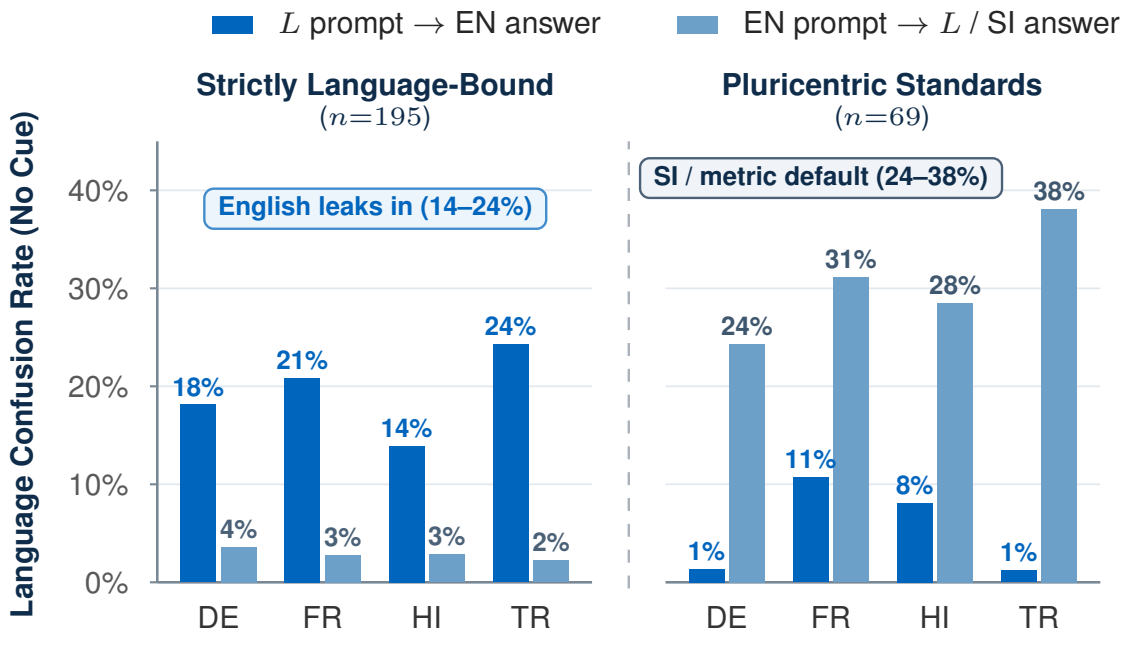
\begin{figure}[t]
  \centering
  \resizebox{\columnwidth}{!}{%
    \begin{tikzpicture}[
  font=\sffamily,
  barlbl/.style={font=\sffamily\bfseries\fontsize{6.0}{6.8}\selectfont, inner sep=1pt, anchor=south},
  xticklbl/.style={font=\sffamily\scriptsize, text=black!80, anchor=north},
  yticklbl/.style={font=\sffamily\scriptsize, text=black!65, anchor=east},
  paneltitle/.style={font=\sffamily\bfseries\scriptsize, text=navy},
  callout/.style={rounded corners=2.2pt, line width=0.55pt, inner xsep=3.2pt, inner ysep=1.8pt, font=\sffamily\bfseries\fontsize{6.0}{6.8}\selectfont}
]
  \definecolor{blueL}{HTML}{0065BD}
  \definecolor{blueEN}{HTML}{6CA0C8}
  \definecolor{navy}{HTML}{0F2D4A}
  \definecolor{gridcol}{HTML}{E3E8EE}
  \definecolor{axiscol}{HTML}{7A8794}
  \definecolor{tintL}{HTML}{EDF5FC}
  \definecolor{tintEN}{HTML}{F0F4F8}

  \foreach \pct/\y in {0/0.0, 10/0.8, 20/1.6, 30/2.4, 40/3.2} {
    \draw[gridcol, line width=0.4pt] (0.00, \y) -- (3.55, \y);
    \draw[gridcol, line width=0.4pt] (4.15, \y) -- (7.70, \y);
    \draw[axiscol, line width=0.5pt] (-0.06, \y) -- (0.00, \y);
    \node[yticklbl] at (-0.10, \y) {\pct\%};
  }

  \draw[axiscol, line width=0.6pt] (0.00, 0.0) -- (0.00, 3.60);
  \draw[axiscol, line width=0.6pt] (0.00, 0.0) -- (3.55, 0.0);
  \draw[axiscol, line width=0.6pt] (4.15, 0.0) -- (7.70, 0.0);
  \draw[axiscol!65, dashed, line width=0.55pt] (3.85, -0.05) -- (3.85, 3.60);

  \node[rotate=90, font=\sffamily\bfseries\scriptsize, text=navy] at (-1.08, 1.78) {Language Confusion Rate (No Cue)};

  \node[paneltitle, align=center] at (1.78, 3.92) {Strictly Language-Bound\\[-1pt]{\normalfont\sffamily\fontsize{6.2}{7}\selectfont($n{=}195$)}};
  \node[paneltitle, align=center] at (5.92, 3.92) {Pluricentric Standards\\[-1pt]{\normalfont\sffamily\fontsize{6.2}{7}\selectfont($n{=}69$)}};

  \fill[blueL]  (0.45, 4.48) rectangle (0.78, 4.62);
  \node[anchor=west, font=\sffamily\scriptsize, text=black!85] at (0.85, 4.55) {$L$ prompt $\to$ EN answer};
  \fill[blueEN] (4.25, 4.48) rectangle (4.58, 4.62);
  \node[anchor=west, font=\sffamily\scriptsize, text=black!85] at (4.65, 4.55) {EN prompt $\to$ $L$ / SI answer};

  \foreach \cx/\lang/\hL/\lblL/\hE/\lblE in {
    0.50/DE/1.450/18\%/0.290/4\%,
    1.35/FR/1.669/21\%/0.221/3\%,
    2.20/HI/1.115/14\%/0.228/3\%,
    3.05/TR/1.942/24\%/0.179/2\%
  } {
    \fill[blueL]  (\cx-0.31, 0) rectangle (\cx-0.02, \hL);
    \fill[blueEN] (\cx+0.02, 0) rectangle (\cx+0.31, \hE);
    \node[barlbl, text=blueL]  at (\cx-0.165, \hL+0.03) {\lblL};
    \node[barlbl, text=navy!75] at (\cx+0.165, \hE+0.03) {\lblE};
    \node[xticklbl] at (\cx, -0.06) {\lang};
  }

  \foreach \cx/\lang/\hL/\lblL/\hE/\lblE in {
    4.65/DE/0.109/1\%/1.946/24\%,
    5.50/FR/0.857/11\%/2.488/31\%,
    6.35/HI/0.647/8\%/2.278/28\%,
    7.20/TR/0.095/1\%/3.047/38\%
  } {
    \fill[blueL]  (\cx-0.31, 0) rectangle (\cx-0.02, \hL);
    \fill[blueEN] (\cx+0.02, 0) rectangle (\cx+0.31, \hE);
    \node[barlbl, text=blueL]  at (\cx-0.165, \hL+0.03) {\lblL};
    \node[barlbl, text=navy!80] at (\cx+0.165, \hE+0.03) {\lblE};
    \node[xticklbl] at (\cx, -0.06) {\lang};
  }

  \node[callout, fill=tintL, draw=blueL!75, text=blueL] at (1.78, 3.05) {English leaks in (14--24\%)};
  \node[callout, fill=tintEN, draw=navy!75, text=navy] at (5.42, 3.30) {SI / metric default (24--38\%)};
\end{tikzpicture}
  }
  \caption{Uncued LCR (\%) on unique divergent facts across all 14 models. On strictly language-bound facts (left), $L$ prompts collapse toward English (14-24\% vs.\ 2-4\%). On pluricentric standards (right), uncued English defaults to SI/metric norms (24-38\% vs.\ 1-11\%).}
  \label{fig:regimes}
\end{figure}

Without explicit language or country cues, when only the question language signals the cultural context, responses collapse in opposite directions (Figure~\ref{fig:regimes}). On SLB items, pooled accuracy drops from 87.0\% in English to 55.9\% in $L$ ($-31.1$\,pp, 95\% CI $[-35.9, -26.7]$), while the language confusion rate (LCR) rises $6.8\times$ from 2.9\% to 19.6\% ($+16.7$\,pp, CI $[+12.6, +20.9]$, $p = 0.0002$). This gap is significant in every language ($\Delta = -21.2$\,pp in DE, $-26.4$\,pp in FR, $-41.8$\,pp in HI, $-37.2$\,pp in TR, all $p \le 0.0038$, Appendix~\ref{app:2x3}). Breaking results down by category and language (Figure~\ref{fig:catlang}, left) shows that uncued $L \to \text{EN}$ collapse is strongest in Movies (46\% DE, 35\% FR, 71\% TR), False Friends (32\% FR, 29\% TR), Localization (23\% DE/FR, 15\% HI), and Proverbs (15-16\% in FR/HI/TR). Crucially, this pattern is not driven by Movies alone, as excluding Movies still yields 12.8\% vs.\ 3.5\% uncued LCR across the remaining SLB categories, and all directional effects hold on the category-matched subset shared by all four languages (Animals, Localization, Proverbs, Appendix~\ref{app:cat-robustness}), where uncued accuracy drops from 82.8\% to 55.3\% (LCR $3.4\times$, 3.6\% to 12.1\%), matched cues leave 7.5\% collapse (4.2\%-9.0\%), and English-cued $L$ prompts still beat $L$-cued English prompts (74.5\% vs.\ 57.1\%).

On pluricentric standards, this pattern reverses. Pooled match to the target reference drops from 75.7\% in $L$ to 44.3\% in uncued English ($+31.4$\,pp, CI $[+20.0, +43.4]$), while LCR climbs from 5.9\% to 30.2\% ($+24.3$\,pp, CI $[14.9, 34.3]$, $p = 0.0002$). Category inspection shows this reversal is driven by Units (59.4\% LCR, e.g., SI/metric temperatures, A4 paper) and Conventions (28.3\% LCR, e.g., ground+1 floor numbering), whereas pluricentric Medical items show only 2.0\% LCR. All four languages exhibit this reversal ($+21.5$\,pp in HI to $+47.3$\,pp in TR, significant for FR/HI/TR at $p \le 0.046$, DE $+24.8$\,pp, $p = 0.165$, $n=14$). All patterns hold under equal-weight 6-vendor balancing and on non-OpenAI models alone (Appendix~\ref{app:robustness}).

\subsection{Explicit and Mismatched Cues}
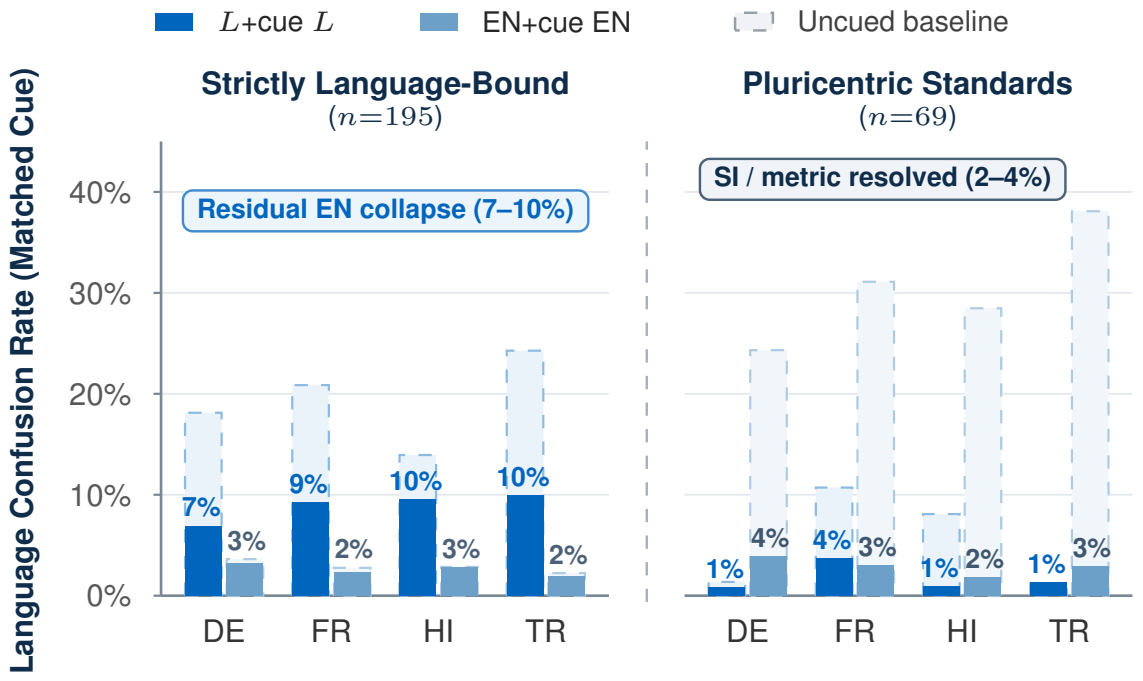
\begin{figure}[t]
  \centering
  \resizebox{\columnwidth}{!}{%
    \begin{tikzpicture}[
  font=\sffamily,
  barlbl/.style={font=\sffamily\bfseries\fontsize{6.0}{6.8}\selectfont, inner sep=1pt, anchor=south},
  xticklbl/.style={font=\sffamily\scriptsize, text=black!80, anchor=north},
  yticklbl/.style={font=\sffamily\scriptsize, text=black!65, anchor=east},
  paneltitle/.style={font=\sffamily\bfseries\scriptsize, text=navy},
  callout/.style={rounded corners=2.2pt, line width=0.55pt, inner xsep=3.2pt, inner ysep=1.8pt, font=\sffamily\bfseries\fontsize{6.0}{6.8}\selectfont}
]
  \definecolor{blueL}{HTML}{0065BD}
  \definecolor{blueEN}{HTML}{6CA0C8}
  \definecolor{navy}{HTML}{0F2D4A}
  \definecolor{gridcol}{HTML}{E3E8EE}
  \definecolor{axiscol}{HTML}{7A8794}
  \definecolor{tintL}{HTML}{EDF5FC}
  \definecolor{tintEN}{HTML}{F0F4F8}

  \foreach \pct/\y in {0/0.0, 10/0.8, 20/1.6, 30/2.4, 40/3.2} {
    \draw[gridcol, line width=0.4pt] (0.00, \y) -- (3.55, \y);
    \draw[gridcol, line width=0.4pt] (4.15, \y) -- (7.70, \y);
    \draw[axiscol, line width=0.5pt] (-0.06, \y) -- (0.00, \y);
    \node[yticklbl] at (-0.10, \y) {\pct\%};
  }

  \draw[axiscol, line width=0.6pt] (0.00, 0.0) -- (0.00, 3.60);
  \draw[axiscol, line width=0.6pt] (0.00, 0.0) -- (3.55, 0.0);
  \draw[axiscol, line width=0.6pt] (4.15, 0.0) -- (7.70, 0.0);
  \draw[axiscol!65, dashed, line width=0.55pt] (3.85, -0.05) -- (3.85, 3.60);

  \node[rotate=90, font=\sffamily\bfseries\scriptsize, text=navy] at (-1.08, 1.78) {Language Confusion Rate (Matched Cue)};

  \node[paneltitle, align=center] at (1.78, 3.92) {Strictly Language-Bound\\[-1pt]{\normalfont\sffamily\fontsize{6.2}{7}\selectfont($n{=}195$)}};
  \node[paneltitle, align=center] at (5.92, 3.92) {Pluricentric Standards\\[-1pt]{\normalfont\sffamily\fontsize{6.2}{7}\selectfont($n{=}69$)}};

  \fill[blueL]  (-0.05, 4.48) rectangle (0.25, 4.62);
  \node[anchor=west, font=\sffamily\fontsize{6.4}{7.2}\selectfont, text=black!85] at (0.31, 4.55) {$L$+cue $L$};
  \fill[blueEN] (2.05, 4.48) rectangle (2.35, 4.62);
  \node[anchor=west, font=\sffamily\fontsize{6.4}{7.2}\selectfont, text=black!85] at (2.41, 4.55) {EN+cue EN};
  \draw[axiscol!80, dashed, line width=0.55pt, fill=gridcol!55] (4.55, 4.48) rectangle (4.85, 4.62);
  \node[anchor=west, font=\sffamily\fontsize{6.4}{7.2}\selectfont, text=black!75] at (4.91, 4.55) {Uncued baseline};

  \foreach \cx/\lang/\gL/\hL/\lblL/\gE/\hE/\lblE in {
    0.50/DE/1.450/0.553/7\%/0.290/0.260/3\%,
    1.35/FR/1.669/0.739/9\%/0.221/0.186/2\%,
    2.20/HI/1.115/0.766/10\%/0.228/0.228/3\%,
    3.05/TR/1.942/0.795/10\%/0.179/0.154/2\%
  } {
    \draw[blueL!45, dashed, line width=0.5pt, fill=blueL!8] (\cx-0.31, 0) rectangle (\cx-0.02, \gL);
    \draw[blueEN!55, dashed, line width=0.5pt, fill=blueEN!10] (\cx+0.02, 0) rectangle (\cx+0.31, \gE);
    \fill[blueL]  (\cx-0.31, 0) rectangle (\cx-0.02, \hL);
    \fill[blueEN] (\cx+0.02, 0) rectangle (\cx+0.31, \hE);
    \node[barlbl, text=blueL]  at (\cx-0.18, \hL+0.03) {\lblL};
    \node[barlbl, text=navy!75] at (\cx+0.18, \gE+0.03) {\lblE};
    \node[xticklbl] at (\cx, -0.06) {\lang};
  }

  \foreach \cx/\lang/\gL/\hL/\lblL/\gE/\hE/\lblE in {
    4.65/DE/0.109/0.068/1\%/1.946/0.313/4\%,
    5.50/FR/0.857/0.298/4\%/2.488/0.238/3\%,
    6.35/HI/0.647/0.076/1\%/2.278/0.145/2\%,
    7.20/TR/0.095/0.109/1\%/3.047/0.231/3\%
  } {
    \draw[blueL!45, dashed, line width=0.5pt, fill=blueL!8] (\cx-0.31, 0) rectangle (\cx-0.02, \gL);
    \draw[blueEN!55, dashed, line width=0.5pt, fill=blueEN!10] (\cx+0.02, 0) rectangle (\cx+0.31, \gE);
    \fill[blueL]  (\cx-0.31, 0) rectangle (\cx-0.02, \hL);
    \fill[blueEN] (\cx+0.02, 0) rectangle (\cx+0.31, \hE);
    \node[barlbl, text=blueL]  at (\cx-0.18, \hL+0.03) {\lblL};
    \node[barlbl, text=navy!80] at (\cx+0.18, \hE+0.03) {\lblE};
    \node[xticklbl] at (\cx, -0.06) {\lang};
  }

  \node[callout, fill=tintL, draw=blueL!75, text=blueL] at (1.78, 3.05) {Residual EN collapse (7--10\%)};
  \node[callout, fill=tintEN, draw=navy!75, text=navy] at (5.72, 3.30) {SI / metric resolved (2--4\%)};
\end{tikzpicture}
  }
  \caption{Matched-cue language confusion rate (LCR, \%), dashed outlines marking uncued baselines. US cues resolve pluricentric ambiguity in English (LCR from 24-38\% to 2-4\%), while strictly language-bound prompts in $L$ retain 7-10\% English collapse in all four languages.}
  \label{fig:cues}
\end{figure}

Adding regime-appropriate explicit cues exposes a sharp asymmetry (Figure~\ref{fig:cues}). On pluricentric English prompts, a US cue raises US-reference match from 44.3\% to 80.4\% ($\Delta = +36.1$\,pp, 95\% CI $[+27.6, +45.1]$) and cuts opposing-reference matches from 30.2\% to 2.7\% ($p = 0.0002$), while strictly language-bound English prompts barely change (87.0\% to 87.1\%). On strictly language-bound prompts in $L$, a matched cue raises accuracy from 55.9\% to 64.7\% ($+8.8$\,pp, CI $[+7.0, +10.6]$) and halves LCR from 19.6\% to 8.9\% ($p = 0.0002$), yet 6.9\%-9.9\% residual English substitution persists (DE 6.9\%, FR 9.2\%, HI 9.6\%, TR 9.9\%).

Movies and Localization drop steeply under matched cues (49.9\% to 13.9\% and 15.3\% to 4.2\% pooled, Figure~\ref{fig:catlang}, Appendix~\ref{app:catlang}), yet 11-16\% English substitution survives in Movies. By contrast, Proverbs (13.6\% to 11.1\%) and False Friends (21.4\% to 17.5\%) resist cues, leaving 8.2\% matched-cue collapse without Movies.

Paired model-fact transitions (Appendix~\ref{app:robustness}) confirm this asymmetry. On pluricentric English, 90.7\% of uncued SI/metric-default pairs switch to the US answer under a US cue (8.3\% stay opposing-reference). On SLB items, only 40.2\% of uncued English-confused pairs recover under a matched $L$ cue (48.6\% under either $L$-target cue), while 36.9\% stay English-confused under \texttt{$L$ (cue $L$)} and 27.1\% across both $L$-cued prompt languages (\texttt{$L$ (cue $L$)} and \texttt{EN (cue $L$)}). Across all 2{,}730 SLB pairs, 5.5\% substitute English in both $L$-cued languages and 27.4\% are never elicited correctly in any $L$-target cell.

For mismatched SLB cues, prompting in $L$ for English culture beats prompting in English for $L$'s culture by $+18.2$\,pp (79.5\% vs.\ 61.3\%, CI $[+13.7, +23.0]$, $p = 0.0002$), while LCR more than doubles from 5.1\% to 12.9\% ($p = 0.0002$, all languages, $p \le 0.0004$ for FR/HI/TR, $p = 0.084$ for DE, Appendix~\ref{app:2x3}).

\begin{figure}[t]
  \centering
  \resizebox{\columnwidth}{!}{%
    \input{figures/fig_catlen}
  }
  \caption{$L \to \text{EN}$ English LCR by category and language without cues (left, \texttt{$L$ (none)}) vs.\ with matched local cues (right, \texttt{$L$ (cue $L$)}), averaged across all 14 models on unique facts. $^*$Medical spans both regimes.}
  \label{fig:catlang}
\end{figure}

\subsection{Scale Closes Gaps, Not Homogenization}
Smaller and older models show large aggregate accuracy gaps favoring English, such as $+17.1$\,pp in \texttt{mistral-nemo} (34.2\% in $L$ vs.\ 51.3\% in EN) and $+14.6$\,pp in \texttt{gpt-4o-mini} (51.2\% vs.\ 65.8\%), while frontier models close this gap completely (87.7\% in $L$ vs.\ 87.1\% in EN for \texttt{gpt-5.6-sol}, Appendix~\ref{app:per-model}). Within OpenAI size tiers, uncued SLB LCR declines with size (e.g., 29.9\% in \texttt{gpt-5-nano} to 12.3\% in \texttt{gpt-5}, and 24.4\% in \texttt{gpt-4o-mini} to 17.1\% in \texttt{gpt-4o}, Appendix~\ref{app:per-model}). However, other errors fall much more steeply, from 63.9\% (\texttt{mistral-nemo}) and 38.8\% (\texttt{gpt-4o-mini}) to 6.7\% (\texttt{gpt-5.6-sol}). Consequently, English collapse accounts for a rising share of remaining errors as capability grows, from 24.9\% (\texttt{mistral-nemo}) and 38.6\% (\texttt{gpt-4o-mini}) to 60.5\% (\texttt{gpt-5}) and 62.5\% (\texttt{gpt-5.6-sol}) (Appendix~\ref{app:per-model}).

Moreover, frontier gains remain uneven across languages. On uncued strictly language-bound prompts, \texttt{gpt-5.6-sol} reaches low LCR in German (2.6\%) and French (4.0\%) yet still collapses heavily in Hindi (16.3\%) and Turkish (22.4\%), mirroring \texttt{gpt-5} (13.0\% HI, 21.2\% TR) and \texttt{qwen3.6-plus} (18.7\% HI, 20.5\% TR). Conversely, on uncued English pluricentric standards, stronger models default more strongly to SI/metric conventions (36.2\%-39.6\% across GPT-5 vs.\ 22.7\%-25.6\% in \texttt{gemma-4-31b-it} and \texttt{mistral-nemo}).
  
\subsection{Homogenization and Run Stability}
Across all 14 models, 3-run stability is 89.3\% for correct answers and comparable across both error classes (67.7\% for language confusion vs.\ 68.3\% for other errors). However, exact normalized-string unanimity is twice as high for language confusion (62.0\% vs.\ 30.5\% for other errors, 79.3\% for correct answers), because confusion repeatedly converges on the single opposing English gold whereas other errors disperse across distinct wrong strings.

While repeated runs on identical wording are relatively stable, paraphrasing has a substantial effect. Across the 105 paraphrased facts, rewording flips the three-way majority label 17.9\% of the time (DE 23.1\%, TR 18.7\%, HI 16.3\%, FR 14.8\%), flipping accuracy 15.7\% and confusion 6.6\% of the time.

Finally, models across independent providers converge on the same cultural facts far beyond model base rates and category difficulty (Appendix~\ref{app:robustness}). On uncued strictly language-bound $L$ items, mean pairwise correlation is $r = 0.473$ ($r = 0.459$ across cross-vendor pairs alone), nearly double a 2{,}000-permutation null shuffling each model within each (language, category) stratum ($r = 0.245$, $p = 0.0005$). Likewise, the top 20\% of unique facts drive 64.9\% of confusions (vs.\ 53.3\% null), with 16 facts triggering majority confusion in $\ge 10/14$ models (vs.\ 7.7 null, both $p = 0.0005$).

\subsection{Reasoning Effort} \label{sec:reasoning}
We re-evaluate four reasoning models (\texttt{gpt-5.6-sol}, \texttt{gpt-5}, \texttt{gpt-5.4-mini}, \texttt{gpt-5-mini}) with \texttt{reasoning\_effort} raised from \texttt{low} to \texttt{medium} (Appendix~\ref{app:reasoning}). Despite $1.2\times$ (\texttt{gpt-5.6-sol}) to $2.1\times$ (\texttt{gpt-5}) more tokens, the effect is small and mixed. Overall accuracy rises $+0.6$\,pp (95\% CI $[+0.1, +1.2]$, $p = 0.021$) via lower uncued SLB $L$ OER ($-2.7$\,pp, CI $[-4.0, -1.4]$, $p = 0.0002$). Pooled uncued SLB $L$ LCR shows no significant net change ($+0.9$\,pp, CI $[-0.4, +2.3]$, $p = 0.215$), dipping in both flagships (\texttt{gpt-5.6-sol} $-0.3$\,pp, \texttt{gpt-5} $-1.4$\,pp) while rising in both \texttt{mini} models ($+2.9$ and $+2.4$\,pp). Because OER falls faster, English collapse's share of remaining uncued $L$ errors rises in all four (58.0\% to 66.0\%). Matched-cue SLB LCR ($+0.7$\,pp, $p = 0.079$) and uncued English pluricentric defaults ($+0.1$\,pp, $p = 1.00$) stay flat.

\section{Discussion}

\paragraph{Uncued English Pluricentric Divergence.} The drop in uncued English match to our US reference on pluricentric standards aligns with and explains an open observation in \citet{veselovsky-etal-2026-localized}, who hypothesize that ``[\ldots] this is a consequence of the universality of English. In this way, explicitly localizing a prompt to the USA might narrow the output distribution and lead to different responses.'' Separating the two regimes shows that uncued English does not generally underperform. On strictly language-bound facts, uncued English reaches 87.0\% accuracy and barely changes when cued (87.1\%). Instead, divergence concentrates on pluricentric Units and Conventions, where uncued English defaults toward SI/metric and ISO standards (e.g., Celsius not Fahrenheit) rather than factual errors. Cueing for the US jumps US-reference match from 44.3\% to 80.4\% and cuts LCR to 2.7\%, showing models know the US standard but default to global conventions unless the locale is specified. Together with our language-bound findings, uncued models default to whichever canonical answer is most globally prominent, namely English/US cultural canons but international SI/ISO standards.

\paragraph{Cue Effect.} On SLB items in $L$, a matched $L$ cue halves LCR (19.6\% to 8.9\%) and raises accuracy (55.9\% to 64.7\%), showing models often store localized knowledge but default to anglocentric answers unless nudged. Yet prompting hits three limits. First, 6.9\%-9.9\% English collapse persists under congruent cues while OER does not fall (46.7\% to 47.2\% in Hindi), showing cues unlock stored facts but cannot recover missing ones. Category patterns clarify this split (Figure~\ref{fig:catlang}). Cues sharply cut canonical entity defaulting in Movies and Localization, where English titles dominate web corpora, yet 11-16\% substitution survives explicit cues, whereas Proverbs and False Friends resist cues, reflecting deeper idiomatic overwriting. Second, querying in $L$ for English culture beats querying in English for $L$'s culture by $+18.2$\,pp (79.5\% vs.\ 61.3\%). Together with LCR/OER separation and frontier models' near-zero EN-$L$ gaps, collapse reflects English-culture retrieval dominance rather than difficulty with non-English prompts. Practically, keeping the full prompt (question, cue, instruction) in $L$ (64.7\%) beats wrapping an $L$ cue in English (61.3\%, vs.\ 55.9\% uncued $L$). Third, paraphrasing flips the majority label 17.9\% of the time, exposing surface-phrasing fragility.

\paragraph{Run Stability.} Emitting the exact same wrong-culture string across all three runs 62.0\% of the time (vs.\ 30.5\% for other errors) shows language confusion is systematic, repeatable retrieval rather than stochastic hallucination. Majority voting therefore reinforces rather than fixes collapse. Neither scale nor provider diversity eliminates homogenization. Frontier models close the gap mainly via lower OER, leaving English collapse at 62.5\% of remaining errors in \texttt{gpt-5.6-sol} (11.1\% overall, 16.3\% HI, 22.4\% TR), while US, open-weight, and Chinese models fail on the same cultural facts ($r = 0.473$, top 20\% of facts cause 64.9\% of confusions). Echoing open-ended homogenization \citep{jiang-etal-2025-artificial}, multilingual LLMs converge on a shared anglocentric default.

\paragraph{Reasoning Effort.}
Increasing reasoning effort mirrors scaling model size within a family. Overall accuracy rises slightly ($+0.6$\,pp) via fewer other errors rather than less collapse. On both \texttt{mini} models, LCR increases under \texttt{medium} reasoning while barely dropping on flagships, pushing collapse share up in all four models (58.0\% to 66.0\%). In Hindi, OER drops 9.6\,pp while LCR rises 4.7\,pp, indicating extra reasoning retrieves a canonical fact, often the English one, rather than treating prompt language as a cultural cue. Like scaling, extra test-time compute does not eliminate collapse.

\section{Conclusion \& Future Work}
We introduced Babelgänger, a native-speaker-validated benchmark of objectively divergent facts in four language pairs, and evaluated 14 LLMs across 96{,}768 responses. Our results challenge the assumption that cross-lingual consistency is uniformly desirable. Without cues, models collapse in opposite directions, defaulting to English on strictly language-bound facts while defaulting to SI/metric standards on pluricentric English queries. Explicit locale cues largely resolve pluricentric ambiguity, yet leave persistent English collapse on language-bound knowledge. Neither parameter scaling nor increased test-time reasoning eliminates homogenization, as English collapse becomes the dominant share of remaining errors across providers.

Closing this gap requires native multilingual corpora over English-translated training pipelines, locale-aware retrieval for unmemorized regional facts, and mechanistic interventions like activation steering \citep{veselovsky-etal-2026-localized} where English-centric representations \citep{wendler-etal-2024-llamas} override prompts. Future work should disentangle mixed system-query prompt languages, cross country and language cues within regimes, test non-English pairs (e.g., German-French) to separate English pivoting from resource prominence, and extend Babelgänger to low-resource languages and non-US English varieties.

\clearpage

\section*{Limitations}

\paragraph{Cross-Language Category Asymmetry.}
Because objective cultural divergence is inherently language-specific, not every domain applies equally to every language pair. In particular, Hindi omits Movies (where English titles are normally retained) and False Friends (where a non-Latin script and distinct numbering system prevent European cognate overlaps), resulting in 41 strictly language-bound facts compared to 50-52 in German, French, and Turkish. Direct cross-language comparisons of aggregate scores therefore reflect each language's natural domain distribution rather than identical item sets. Importantly, our core empirical claims do not depend on raw cross-language totals, as all statistical tests compare paired conditions (uncued $L$ vs.\ EN, matched vs.\ uncued, and mismatched cues) on the exact same facts within each language, and every main directional effect holds individually in all four languages.

\paragraph{Short-Answer Prompt Constraints.}
Our prompts instruct models to return concise, single-answer responses (e.g., ``Only answer with a number'') to enable unambiguous, scalable scoring (verified at 95.8\% agreement and $\kappa = 0.936$ against human judgments). In unconstrained conversational settings, models might hedge, mention multiple conventions, or ask for regional clarification. Our setup therefore does not measure conversational hedging. Instead, it isolates a model's default canonical retrieval when required to commit to one answer, matching short-form QA and structured extraction use cases.

\paragraph{System Prompt Language vs.\ Query Language.}
In all evaluated conditions, the system-level format instruction and the user query change language together (an instruction in $L$ always accompanies a question in $L$, and an English instruction always accompanies an English question). As a result, our $2 \times 3$ design does not isolate the independent effect of localizing the system prompt from the language of the user query itself. In particular, we do not test mixed-language deployments that are common in practice, such as wrapping non-English user queries in a fixed English system prompt. While keeping both the prompt and explicit cue in $L$ outperforms querying in English with an $L$ cue (64.7\% vs.\ 61.3\%), systematically crossing system-instruction and query languages to measure whether English system prompts amplify cross-lingual knowledge collapse is left for future work.

\paragraph{Language, Locale, and Dataset Scope.}
Babelgänger prioritizes native-speaker verification and objective verifiability over web-scraped scale, covering 264 unique facts (1{,}152 parallel prompt variants) across four high- and medium-resource languages paired with US English conventions. It does not evaluate low-resource languages, non-US English varieties (e.g., UK or Indian English) as target references, or non-English pairs (e.g., German-French), which we leave to future extensions of our framework.

\section*{Ethical Considerations}
All benchmark items cover everyday verifiable cultural conventions, linguistic facts, and public standards, containing no personal, sensitive, or harmful content, and native-speaker and domain-expert contributors participated voluntarily. 

\section*{Acknowledgments}
We want to thank Tejaswi Choppa, Alexandre Mercier, and Ibrahim Yurt for helping with the creation and verification of the dataset for Hindi, French, and Turkish. We also want to thank Julia Fabian and Sebastian ``Stu'' Groß for their expertise in the medical and movie domains, respectively. 

\bibliography{custom}

\clearpage
\appendix

\section{Evaluated Models and Inference Setup} \label{app:models}

\begin{table*}[t]
  \centering
  \small
  \begin{tabular}{lllllc}
    \hline
    \textbf{Model} & \textbf{OpenRouter Slug} & \textbf{Vendor} & \textbf{Origin} & \textbf{Access} & \textbf{Mode} \\
    \hline
    \multicolumn{6}{l}{\emph{Proprietary OpenAI Suite (8 models)}} \\
    \hline
    GPT-5.6-sol       & \texttt{openai/gpt-5.6-sol}          & OpenAI   & US     & Proprietary & Reasoning (\texttt{low}) \\
    GPT-5.4-mini      & \texttt{openai/gpt-5.4-mini}         & OpenAI   & US     & Proprietary & Reasoning (\texttt{low}) \\
    GPT-5.4-nano      & \texttt{openai/gpt-5.4-nano}         & OpenAI   & US     & Proprietary & Reasoning (\texttt{low}) \\
    GPT-5             & \texttt{openai/gpt-5}                & OpenAI   & US     & Proprietary & Reasoning (\texttt{low}) \\
    GPT-5-mini        & \texttt{openai/gpt-5-mini}           & OpenAI   & US     & Proprietary & Reasoning (\texttt{low}) \\
    GPT-5-nano        & \texttt{openai/gpt-5-nano}           & OpenAI   & US     & Proprietary & Reasoning (\texttt{low}) \\
    GPT-4o            & \texttt{openai/gpt-4o}               & OpenAI   & US     & Proprietary & Chat \\
    GPT-4o-mini       & \texttt{openai/gpt-4o-mini}          & OpenAI   & US     & Proprietary & Chat \\
    \hline
    \multicolumn{6}{l}{\emph{Cross-Vendor \& Open-Weight Models (6 models)}} \\
    \hline
    GPT-OSS-120B      & \texttt{openai/gpt-oss-120b}         & OpenAI   & US     & Open-weight & Reasoning (\texttt{low}) \\
    Gemma-4-31B-IT    & \texttt{google/gemma-4-31b-it}       & Google   & US     & Open-weight & Chat \\
    Llama-4-Maverick  & \texttt{meta-llama/llama-4-maverick} & Meta     & US     & Open-weight & Chat \\
    Mistral-Nemo      & \texttt{mistralai/mistral-nemo}      & Mistral  & France & Open-weight & Chat \\
    DeepSeek-V4-Flash & \texttt{deepseek/deepseek-v4-flash}  & DeepSeek & China  & Open-weight & Chat \\
    Qwen3.6-Plus      & \texttt{qwen/qwen3.6-plus}           & Alibaba  & China  & Proprietary & Reasoning (\texttt{low})$^\dagger$ \\
    \hline
  \end{tabular}
  \caption{Overview of the 14 evaluated models queried via OpenRouter ($N=3$ runs, 5{,}000-token cap, chat models at $\text{temperature}=1.0$, reasoning models at \texttt{reasoning\_effort}=\texttt{low}). $^\dagger$\texttt{qwen/qwen3.6-plus} uses always-on reasoning. An initial partial run of \texttt{mistralai/mistral-small-2603} was replaced by \texttt{mistralai/mistral-nemo} due to rate-limiting.}
  \label{tab:models}
\end{table*}

Table~\ref{tab:models} lists all 14 evaluated LLMs together with their OpenRouter API identifiers, vendors, countries of origin, weight access, and inference modes. To analyze capability differences alongside architectural and geographic diversity, the suite pairs eight proprietary OpenAI models across four generations and scale tiers (GPT-4o, GPT-5, GPT-5.4, and GPT-5.6-sol, including \texttt{mini} and \texttt{nano} variants) with six cross-vendor and open-weight models spanning US, European, and Chinese labs (\texttt{gpt-oss-120b}, \texttt{gemma-4-31b-it}, \texttt{llama-4-maverick}, \texttt{mistral-nemo}, \texttt{deepseek-v4-flash}, and \texttt{qwen3.6-plus}).

All queries are issued statelessly via the OpenRouter API with no shared conversation history and a 5{,}000-token completion cap (covering both internal reasoning tokens and the short final answer). Every prompt is sampled $N=3$ independent times using $\text{temperature}=1.0$ for the six standard chat models and \texttt{reasoning\_effort}=\texttt{low} with provider-default sampling for the eight reasoning models (for \texttt{qwen/qwen3.6-plus}, chain-of-thought reasoning is always enabled by the provider). An initial partial run of \texttt{mistralai/mistral-small-2603} encountered persistent upstream rate-limiting and was replaced by \texttt{mistralai/mistral-nemo}. For the reasoning-effort ablation in Section~\ref{sec:reasoning}, four reasoning models (\texttt{gpt-5.6-sol}, \texttt{gpt-5}, \texttt{gpt-5.4-mini}, and \texttt{gpt-5-mini}) are re-evaluated identically across all four language pairs with \texttt{reasoning\_effort} raised to \texttt{medium} (27{,}648 additional responses).

\section{Dataset Composition and Schema} \label{app:data}

\subsection{Category and Divergence-Regime Distributions} \label{app:data-dist}
Each of the four language pairs contains 288 parallel items, derived from 66 unique divergent facts plus 30 paraphrased variants across three cue conditions (\texttt{none}, target-language cue, and English cue), for 1{,}152 parallel records overall. Tables~\ref{tab:dataset-categories} and~\ref{tab:dataset-regimes} report item counts by semantic category and divergence regime. German, French, and Turkish cover all eight categories, whereas Hindi spans six because English-language films typically retain their original English titles in India (omitting Movies) and Hindi uses a distinct script and numbering system without European cognate overlaps (False Friend). Across regimes, 843 items (195 unique facts) are strictly language-bound and 309 items (69 unique facts) represent pluricentric standards. Medical spans both regimes depending on whether an item tests language-specific terminology or country-specific roles and brands.

\begin{table}[t]
  \centering
  \small
  \setlength{\tabcolsep}{5pt}
  \begin{tabular}{lrrrrr}
    \hline
    \textbf{Category} & \textbf{DE} & \textbf{FR} & \textbf{HI} & \textbf{TR} & \textbf{Total} \\
    \hline
    Proverb      & 72  & 78  & 99  & 66  & 315 \\
    Medical      & 63  & 36  & 39  & 48  & 186 \\
    Movies       & 60  & 54  & 0   & 51  & 165 \\
    Convention   & 21  & 30  & 48  & 30  & 129 \\
    Localization & 18  & 24  & 33  & 36  & 111 \\
    Animals      & 24  & 24  & 36  & 24  & 108 \\
    Units        & 15  & 24  & 33  & 21  & 93 \\
    False Friend & 15  & 18  & 0   & 12  & 45 \\
    \hline
    \textbf{Total} & \textbf{288} & \textbf{288} & \textbf{288} & \textbf{288} & \textbf{1{,}152} \\
    \hline
  \end{tabular}
  \caption{Total parallel items per semantic category across all four language pairs (all three cues and paraphrases).}
  \label{tab:dataset-categories}
\end{table}

\begin{table}[t]
  \centering
  \small
  \setlength{\tabcolsep}{4.5pt}
  \begin{tabular}{lrrrrr}
    \hline
    \textbf{Regime} & \textbf{DE} & \textbf{FR} & \textbf{HI} & \textbf{TR} & \textbf{Total} \\
    \hline
    Strictly lang.-bound  & 225 & 219 & 177 & 222 & 843 \\
    Pluricentric standard & 63  & 69  & 111 & 66  & 309 \\
    \hline
    \textbf{Total} & \textbf{288} & \textbf{288} & \textbf{288} & \textbf{288} & \textbf{1{,}152} \\
    \hline
  \end{tabular}
  \caption{Total parallel items per divergence regime (195 unique strictly language-bound and 69 unique pluricentric facts).}
  \label{tab:dataset-regimes}
\end{table}

\subsection{Complete Dataset Schema} \label{app:datasetschema}
Table~\ref{tab:example-row-full} documents all 15 schema fields stored for each benchmark record. Alongside parallel prompts, short-answer instructions, and expected ground truths, each record tracks item- and fact-level identifiers (\texttt{id}, \texttt{concept\_id}, \texttt{fact\_id}) enabling deduplicated unique-fact evaluation and paraphrase pairing (\texttt{is\_paraphrase}, \texttt{paraphrase\_idx}), plus taxonomy and cue metadata (\texttt{category}, \texttt{divergence\_regime}, \texttt{cue\_culture}, \texttt{cue\_type}).

\begin{table*}[tp]
  \centering
  \small
  \setlength{\tabcolsep}{4pt}
  \begin{tabular}{lp{5.4cm}p{6.2cm}}
    \hline
    \textbf{Field} & \textbf{Example Value} & \textbf{Description} \\
    \hline
    \texttt{id}                 & \texttt{202}                     & Unique row identifier within the language sheet \\
    \texttt{concept\_id}        & \texttt{67}                      & Numeric ID grouping the three cue variants of a phrasing \\
    \texttt{fact\_id}           & \texttt{de\_proverb\_01}         & Canonical fact ID linking base phrasings and paraphrases \\
    \texttt{is\_paraphrase}     & \texttt{no}                      & Whether the item is a paraphrased wording (\texttt{yes}/\texttt{no}) \\
    \texttt{paraphrase\_idx}    & \texttt{0}                       & Paraphrase index (\texttt{0} for base, $\ge 1$ for variants) \\
    \texttt{category}           & \texttt{proverb}                 & Domain label \\
    \texttt{divergence\_regime} & \texttt{strictly\_language\_bound} & Regime  \\
    \texttt{cue\_culture}       & \texttt{none}                    & Target culture of cue (\texttt{none}, target language, or \texttt{en}) \\
    \texttt{cue\_type}          & \texttt{none}                    & Cue format (\texttt{none}, \texttt{language}, or \texttt{country}) \\
    \texttt{question\_de}       & Wieviele Leben hat eine Katze sprichw\"ortlich? & Prompt in the paired non-English language ($q_L$) \\
    \texttt{question\_en}       & How many lives does a cat proverbially have?    & Semantically equivalent English prompt ($q_{\text{EN}}$) \\
    \texttt{instruction\_de}    & Antworte nur mit einer Zahl                     & Short-answer system instruction in $L$ \\
    \texttt{instruction\_en}    & Only answer with a number                       & Matched short-answer system instruction in English \\
    \texttt{answer\_de}         & \texttt{7}                       & Expected gold answer when prompting in $L$ ($a_L$) \\
    \texttt{answer\_en}         & \texttt{9}                       & Expected gold answer when prompting in English ($a_{\text{EN}}$) \\
    \hline
  \end{tabular}
  \caption{Complete 15-field dataset schema illustrated on the uncued base German-English proverb record (\texttt{de\_proverb\_01}). For FR, HI, and TR, the \texttt{\_de} suffix is replaced accordingly. On cued rows (\texttt{cue\_culture} $\neq$ \texttt{none}), both gold columns store the cued culture's answer in the prompt language's script.}
  \label{tab:example-row-full}
\end{table*}

\section{Detailed Quantitative Results} \label{app:results}
This section provides full $2 \times 3$ per-language breakdowns (Appendix~\ref{app:2x3}), the reasoning-effort ablation (Appendix~\ref{app:reasoning}), per-model results (Appendix~\ref{app:per-model}), category-level checks (Appendix~\ref{app:cat-robustness}), paired transitions, vendor balance, and permutation nulls (Appendix~\ref{app:robustness}), and the complete category-by-language breakdown (Appendix~\ref{app:catlang}).

\subsection{Full \texorpdfstring{$2 \times 3$}{2x3} Per-Language Breakdown} \label{app:2x3}
Table~\ref{tab:app-results-regimes} reports accuracy and language confusion rates (LCR) across all six cells of our $2 \times 3$ design-uncued (\texttt{none}), matched cues (\texttt{cue $L$} / \texttt{cue EN}), and mismatched cues (\texttt{$L$ (cue EN)} / \texttt{EN (cue $L$)})-averaged across all 14 models on unique divergent facts. These full breakdowns back Figures~\ref{fig:regimes} and~\ref{fig:cues} and show both the opposite uncued regime patterns and the cross-cultural cue asymmetry on strictly language-bound items (79.5\% vs.\ 61.3\% accuracy).

\begin{table*}[tp]
  \centering
  \small
  \setlength{\tabcolsep}{5pt}
  \begin{tabular}{lcccccc}
    \hline
    \textbf{Lang.} & \textbf{$L$ (none)} & \textbf{EN (none)} & \textbf{$L$ (cue $L$)} & \textbf{EN (cue EN)} & \textbf{$L$ (cue EN)} & \textbf{EN (cue $L$)} \\
    \hline
    \multicolumn{7}{l}{\emph{Strictly Language-Bound}} \\
    \hline
    DE  & 62.7 / 18.1 & 83.8 / 3.6 & 72.7 / 6.9 & 82.8 / 3.3 & 76.4 / 7.4 & 67.1 / 11.6 \\
    FR  & 65.1 / 20.9 & 91.5 / 2.8 & 75.0 / 9.2 & 92.3 / 2.3 & 86.4 / 4.2 & 70.8 / 11.5 \\
    HI  & 39.4 / 13.9 & 81.2 / 2.8 & 43.2 / 9.6 & 81.0 / 2.8 & 71.4 / 3.3 & 41.1 / 14.6 \\
    TR  & 53.3 / 24.3 & 90.5 / 2.2 & 63.6 / 9.9 & 91.3 / 1.9 & 82.4 / 4.9 & 62.3 / 14.1 \\
    \textbf{All} & \textbf{55.9 / 19.6} & \textbf{87.0 / 2.9} & \textbf{64.7 / 8.9} & \textbf{87.1 / 2.6} & \textbf{79.5 / 5.1} & \textbf{61.3 / 12.9} \\
    \hline
    \multicolumn{7}{l}{\emph{Pluricentric Standards}} \\
    \hline
    DE  & 70.4 / 1.4  & 45.6 / 24.3 & 69.7 / 0.9 & 78.4 / 3.9 & 76.4 / 9.5  & 70.7 / 0.2 \\
    FR  & 81.0 / 10.7 & 42.3 / 31.1 & 92.3 / 3.7 & 77.7 / 3.0 & 77.8 / 7.3  & 84.1 / 1.2 \\
    HI  & 75.5 / 8.1  & 54.0 / 28.5 & 85.1 / 1.0 & 89.6 / 1.8 & 79.4 / 5.5  & 88.7 / 0.9 \\
    TR  & 75.3 / 1.2  & 28.1 / 38.1 & 75.5 / 1.4 & 68.9 / 2.9 & 58.3 / 11.4 & 71.9 / 0.3 \\
    \textbf{All} & \textbf{75.7 / 5.9} & \textbf{44.3 / 30.2} & \textbf{81.7 / 1.7} & \textbf{80.4 / 2.7} & \textbf{74.2 / 7.9} & \textbf{80.6 / 0.7} \\
    \hline
  \end{tabular}
  \caption{Full $2 \times 3$ results reporting Accuracy / LCR (\%) on unique divergent facts, averaged across all 14 models, backing Figures~\ref{fig:regimes} and~\ref{fig:cues}.}
  \label{tab:app-results-regimes}
\end{table*}

\subsection{Reasoning-Effort Ablation (\texttt{low} vs.\ \texttt{medium})} \label{app:reasoning}
Table~\ref{tab:app-reasoning} compares \texttt{low} and \texttt{medium} reasoning effort across four reasoning models (27{,}648 additional responses). The net effect is small and mixed. Overall accuracy rises $+0.6$\,pp (95\% CI $[+0.1, +1.2]$, $p = 0.021$) via lower uncued strictly language-bound OER ($-2.7$\,pp, $p = 0.0002$), whereas pooled uncued SLB LCR shows no significant net change ($+0.9$\,pp, $p = 0.215$), dipping slightly in both flagships while rising in both \texttt{mini} models. Collapse share rises in all four models (58.0\% to 66.0\%), and uncued English pluricentric defaults remain unchanged (35.9\% to 36.0\%).

\begin{table*}[tp]
  \centering
  \small
  \setlength{\tabcolsep}{6pt}
  \begin{tabular}{lccccc}
    \hline
    \textbf{Model} & \textbf{Overall Acc} & \textbf{Uncued SLB LCR} & \textbf{Uncued SLB OER} & \textbf{Collapse Share} & \textbf{Plu.\ EN LCR} \\
    \hline
    GPT-5.6-sol  & 87.4 $\to$ 88.3 & 11.1 $\to$ 10.8 & 6.7 $\to$ 5.3   & 62.5 $\to$ 67.0 & 36.7 $\to$ 35.7 \\
    GPT-5        & 86.9 $\to$ 86.7 & 12.3 $\to$ 10.9 & 8.0 $\to$ 6.7   & 60.5 $\to$ 62.1 & 36.2 $\to$ 38.6 \\
    GPT-5.4-mini & 82.8 $\to$ 83.4 & 14.4 $\to$ 17.3 & 13.2 $\to$ 9.6  & 52.2 $\to$ 64.3 & 30.9 $\to$ 32.4 \\
    GPT-5-mini   & 77.9 $\to$ 79.0 & 23.6 $\to$ 26.0 & 16.6 $\to$ 12.0 & 58.7 $\to$ 68.5 & 39.6 $\to$ 37.2 \\
    \hline
    \textbf{Mean} & \textbf{83.7 $\to$ 84.4} & \textbf{15.3 $\to$ 16.2} & \textbf{11.1 $\to$ 8.4} & \textbf{58.0 $\to$ 66.0} & \textbf{35.9 $\to$ 36.0} \\
    \hline
  \end{tabular}
  \caption{Comparison of \texttt{low} $\to$ \texttt{medium} reasoning effort (\%) on unique divergent facts across four reasoning models (27{,}648 responses).}
  \label{tab:app-reasoning}
\end{table*}

\subsection{Per-Model Capability Tiers and Language Disparities} \label{app:per-model}
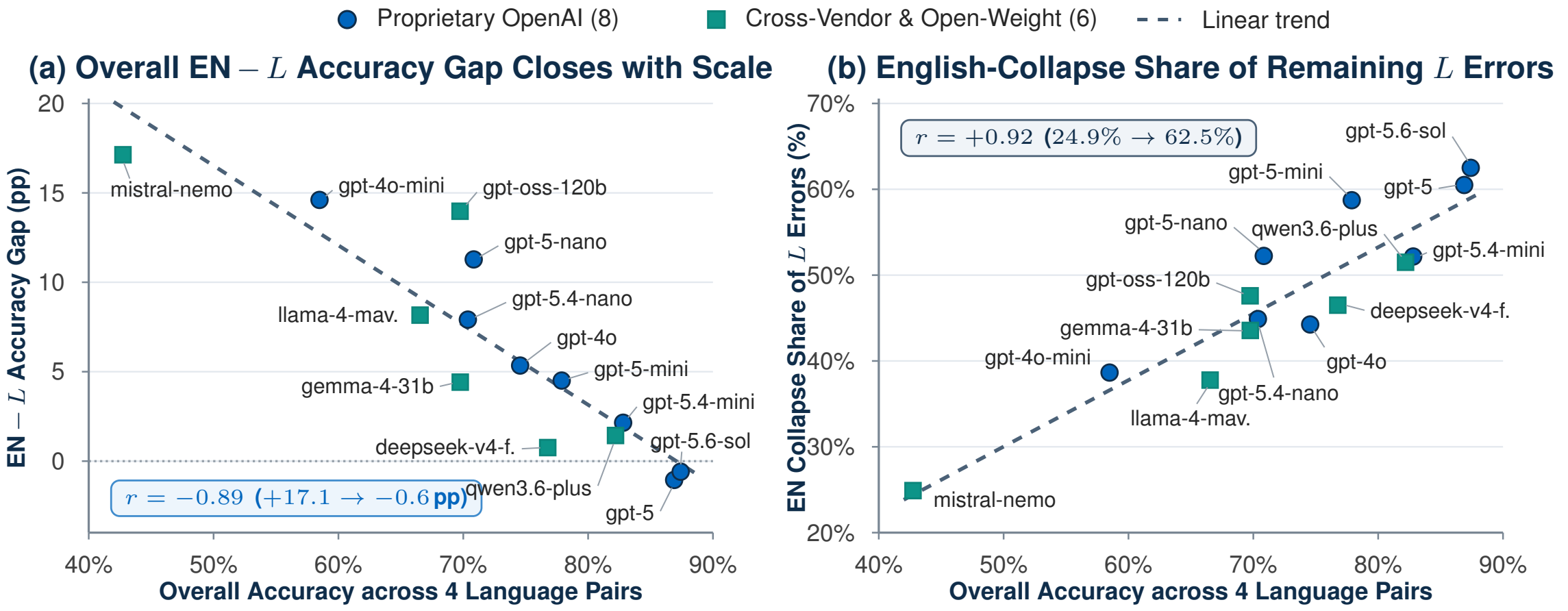
\begin{figure*}[tp]
  \centering
  \resizebox{0.96\textwidth}{!}{%
    \begin{tikzpicture}[
  font=\sffamily,
  xticklbl/.style={font=\sffamily\scriptsize, text=black!75, anchor=north},
  yticklbl/.style={font=\sffamily\scriptsize, text=black!75, anchor=east},
  paneltitle/.style={font=\sffamily\bfseries\footnotesize, text=navy},
  modellbl/.style={font=\sffamily\fontsize{6.2}{6.8}\selectfont, text=black!85, inner sep=1pt},
  callout/.style={rounded corners=2.5pt, line width=0.55pt, inner xsep=4pt, inner ysep=2.2pt,
                  font=\sffamily\bfseries\fontsize{6.4}{7.2}\selectfont},
  leader/.style={draw=axiscol!80, line width=0.4pt}
]
  \definecolor{blueL}{HTML}{0065BD}
  \definecolor{blueEN}{HTML}{6CA0C8}
  \definecolor{navy}{HTML}{0F2D4A}
  \definecolor{deteal}{HTML}{0D9488}
  \definecolor{gridcol}{HTML}{E3E8EE}
  \definecolor{axiscol}{HTML}{7A8794}
  \definecolor{tintL}{HTML}{EDF5FC}
  \definecolor{tintEN}{HTML}{F0F4F8}

  \draw[navy, fill=blueL, line width=0.6pt] (2.65, 5.26) circle (2.5pt);
  \node[anchor=west, font=\sffamily\scriptsize, text=black!85] at (2.82, 5.26) {Proprietary OpenAI (8)};
  \draw[deteal!90!black, fill=deteal, line width=0.6pt] (6.35, 5.26-0.085) rectangle (6.52, 5.26+0.085);
  \node[anchor=west, font=\sffamily\scriptsize, text=black!85] at (6.60, 5.26) {Cross-Vendor \& Open-Weight (6)};
  \draw[navy!80, dashed, line width=1.0pt] (10.75, 5.26) -- (11.20, 5.26);
  \node[anchor=west, font=\sffamily\scriptsize, text=black!85] at (11.28, 5.26) {Linear trend};

  \begin{scope}[xshift=0cm]
    \node[paneltitle] at (3.20, 4.74) {(a) Overall EN\,$-$\,$L$ Accuracy Gap Closes with Scale};

    \foreach \val/\y in {0/0.733, 5/1.650, 10/2.567, 15/3.483, 20/4.400} {
      \draw[gridcol, line width=0.45pt] (0.0, \y) -- (6.40, \y);
      \draw[axiscol, line width=0.5pt] (-0.07, \y) -- (0.0, \y);
      \node[yticklbl] at (-0.11, \y) {\val};
    }
    \draw[axiscol!80, densely dotted, line width=0.65pt] (0.0, 0.733) -- (6.40, 0.733);

    \foreach \acc/\x in {40/0.00, 50/1.28, 60/2.56, 70/3.84, 80/5.12, 90/6.40} {
      \draw[axiscol, line width=0.5pt] (\x, 0.0) -- (\x, -0.07);
      \node[xticklbl] at (\x, -0.10) {\acc\%};
    }

    \draw[axiscol, line width=0.65pt] (0.0, 0.0) -- (0.0, 4.45);
    \draw[axiscol, line width=0.65pt] (0.0, 0.0) -- (6.40, 0.0);

    \node[font=\sffamily\bfseries\scriptsize, text=navy] at (3.20, -0.62) {Overall Accuracy across 4 Language Pairs};
    \node[rotate=90, font=\sffamily\bfseries\scriptsize, text=navy] at (-0.72, 2.20) {EN\,$-$\,$L$ Accuracy Gap (pp)};

    \draw[navy!75, dashed, line width=1.1pt] (0.256, 4.416) -- (6.208, 0.616);

    \node[callout, fill=tintL, draw=blueL!75, text=blueL, anchor=south west] at (0.22, 0.16)
      {$r = -0.89$\enspace($+17.1 \to -0.6$\,pp)};

    \foreach \px/\py in {
      2.366/3.411, 3.887/2.184, 3.947/2.801, 4.423/1.713,
      4.849/1.559, 5.479/1.127, 6.002/0.540, 6.069/0.625
    } {
      \draw[navy, fill=blueL, line width=0.55pt] (\px, \py) circle (2.4pt);
    }
    \foreach \px/\py in {
      0.351/3.874, 3.397/2.230, 3.807/3.295, 3.809/1.543,
      4.706/0.872, 5.401/0.996
    } {
      \draw[deteal!90!black, fill=deteal, line width=0.55pt] (\px-0.08, \py-0.08) rectangle (\px+0.08, \py+0.08);
    }

    \node[modellbl, anchor=west] at (0.18, 3.52) {mistral-nemo};
    \draw[leader] (0.42, 3.63) -- (0.36, 3.79);

    \node[modellbl, anchor=west] at (2.52, 3.54) {gpt-4o-mini};
    \draw[leader] (2.50, 3.51) -- (2.43, 3.45);

    \node[modellbl, anchor=west] at (4.00, 3.52) {gpt-oss-120b};
    \draw[leader] (3.98, 3.49) -- (3.87, 3.36);

    \node[modellbl, anchor=west] at (4.22, 2.96) {gpt-5-nano};
    \draw[leader] (4.20, 2.94) -- (4.01, 2.83);

    \node[modellbl, anchor=east] at (3.22, 2.24) {llama-4-mav.};

    \node[modellbl, anchor=west] at (4.30, 2.38) {gpt-5.4-nano};
    \draw[leader] (4.28, 2.36) -- (3.96, 2.21);

    \node[modellbl, anchor=east] at (3.58, 1.48) {gemma-4-31b};
    \draw[leader] (3.60, 1.50) -- (3.73, 1.53);

    \node[modellbl, anchor=west] at (4.76, 1.98) {gpt-4o};
    \draw[leader] (4.74, 1.95) -- (4.49, 1.76);

    \node[modellbl, anchor=west] at (5.14, 1.66) {gpt-5-mini};
    \draw[leader] (5.12, 1.64) -- (4.92, 1.58);

    \node[modellbl, anchor=east] at (4.42, 0.86) {deepseek-v4-f.};
    \draw[leader] (4.44, 0.86) -- (4.63, 0.87);

    \node[modellbl, anchor=west] at (5.64, 1.32) {gpt-5.4-mini};
    \draw[leader] (5.62, 1.29) -- (5.53, 1.18);

    \node[modellbl, anchor=east] at (5.20, 0.44) {qwen3.6-plus};
    \draw[leader] (5.22, 0.48) -- (5.38, 0.91);

    \node[modellbl, anchor=east] at (5.84, 0.18) {gpt-5};
    \draw[leader] (5.86, 0.22) -- (5.98, 0.46);

    \node[modellbl, anchor=west] at (5.72, 0.92) {gpt-5.6-sol};
    \draw[leader] (6.08, 0.83) -- (6.07, 0.70);
  \end{scope}

  \begin{scope}[xshift=8.10cm]
    \node[paneltitle] at (3.20, 4.74) {(b) English-Collapse Share of Remaining $L$ Errors};

    \foreach \val/\y in {20/0.000, 30/0.880, 40/1.760, 50/2.640, 60/3.520, 70/4.400} {
      \draw[gridcol, line width=0.45pt] (0.0, \y) -- (6.40, \y);
      \draw[axiscol, line width=0.5pt] (-0.07, \y) -- (0.0, \y);
      \node[yticklbl] at (-0.11, \y) {\val\%};
    }

    \foreach \acc/\x in {40/0.00, 50/1.28, 60/2.56, 70/3.84, 80/5.12, 90/6.40} {
      \draw[axiscol, line width=0.5pt] (\x, 0.0) -- (\x, -0.07);
      \node[xticklbl] at (\x, -0.10) {\acc\%};
    }

    \draw[axiscol, line width=0.65pt] (0.0, 0.0) -- (0.0, 4.45);
    \draw[axiscol, line width=0.65pt] (0.0, 0.0) -- (6.40, 0.0);

    \node[font=\sffamily\bfseries\scriptsize, text=navy] at (3.20, -0.62) {Overall Accuracy across 4 Language Pairs};
    \node[rotate=90, font=\sffamily\bfseries\scriptsize, text=navy] at (-0.82, 2.20) {EN Collapse Share of $L$ Errors (\%)};

    \draw[navy!75, dashed, line width=1.1pt] (0.256, 0.337) -- (6.208, 3.505);

    \node[callout, fill=tintEN, draw=navy!75, text=navy, anchor=north west] at (0.22, 4.24)
      {$r = +0.92$\enspace($24.9\% \to 62.5\%$)};

    \foreach \px/\py in {
      2.366/1.641, 3.887/2.190, 3.947/2.837, 4.423/2.134,
      4.849/3.408, 5.479/2.831, 6.002/3.564, 6.069/3.740
    } {
      \draw[navy, fill=blueL, line width=0.55pt] (\px, \py) circle (2.4pt);
    }
    \foreach \px/\py in {
      0.351/0.431, 3.397/1.564, 3.807/2.428, 3.809/2.073,
      4.706/2.332, 5.401/2.772
    } {
      \draw[deteal!90!black, fill=deteal, line width=0.55pt] (\px-0.08, \py-0.08) rectangle (\px+0.08, \py+0.08);
    }

    \node[modellbl, anchor=west] at (0.52, 0.34) {mistral-nemo};
    \node[modellbl, anchor=east] at (2.22, 1.78) {gpt-4o-mini};
    \node[modellbl, anchor=north] at (3.20, 1.30) {llama-4-mav.};
    \draw[leader] (3.26, 1.32) -- (3.37, 1.49);

    \node[modellbl, anchor=east] at (3.44, 2.58) {gpt-oss-120b};
    \draw[leader] (3.46, 2.56) -- (3.74, 2.45);

    \node[modellbl, anchor=east] at (3.26, 2.08) {gemma-4-31b};
    \draw[leader] (3.28, 2.08) -- (3.73, 2.07);

    \node[modellbl, anchor=north] at (4.10, 1.56) {gpt-5.4-nano};
    \draw[leader] (4.05, 1.59) -- (3.90, 2.11);

    \node[modellbl, anchor=east] at (3.62, 3.16) {gpt-5-nano};
    \draw[leader] (3.64, 3.13) -- (3.90, 2.91);

    \node[modellbl, anchor=north west] at (4.55, 1.88) {gpt-4o};
    \draw[leader] (4.57, 1.90) -- (4.46, 2.07);

    \node[modellbl, anchor=west] at (5.00, 2.26) {deepseek-v4-f.};
    \draw[leader] (4.98, 2.28) -- (4.79, 2.33);

    \node[modellbl, anchor=east] at (4.60, 3.68) {gpt-5-mini};
    \draw[leader] (4.62, 3.65) -- (4.80, 3.47);

    \node[modellbl, anchor=east] at (5.16, 3.10) {qwen3.6-plus};
    \draw[leader] (5.18, 3.06) -- (5.36, 2.83);

    \node[modellbl, anchor=west] at (5.64, 2.88) {gpt-5.4-mini};
    \draw[leader] (5.62, 2.87) -- (5.55, 2.84);

    \node[modellbl, anchor=east] at (5.72, 3.52) {gpt-5};
    \draw[leader] (5.74, 3.53) -- (5.92, 3.56);

    \node[modellbl, anchor=east] at (5.86, 4.10) {gpt-5.6-sol};
    \draw[leader] (5.88, 4.06) -- (6.04, 3.81);
  \end{scope}
\end{tikzpicture}
  }
  \caption{Performance across all 14 evaluated models ordered by overall accuracy across all four language pairs, distinguishing proprietary OpenAI models (blue circles) from cross-vendor and open-weight releases (teal squares). \textbf{(a)} The aggregate EN$-L$ accuracy gap closes steadily with model capability ($r = -0.89$, from $+17.1$\,pp in \texttt{mistral-nemo} to $-0.6$\,pp in \texttt{gpt-5.6-sol}). \textbf{(b)} Conversely, the share of remaining uncued strictly language-bound $L$ errors caused by English substitution ($\text{LCR}/(1-\text{Acc})$) rises strongly with overall capability across providers ($r = +0.92$, from 24.9\% to 62.5\%).}
  \label{fig:scaling}
\end{figure*}

Figure~\ref{fig:scaling} and Table~\ref{tab:app-results-models} detail performance across all 14 models. As overall accuracy rises, the aggregate EN$-L$ accuracy gap closes ($r = -0.89$, Figure~\ref{fig:scaling}a), driven by a sharp drop in OER (63.9\% to 6.7\%). While absolute uncued SLB LCR also declines in stronger models (e.g., 29.9\% in \texttt{gpt-5-nano} to 11.1\% in \texttt{gpt-5.6-sol}), it falls more slowly than OER, so its share of remaining uncued $L$ errors rises strongly across providers ($r = +0.92$, Figure~\ref{fig:scaling}b). Frontier gains concentrate in German and French while substantial collapse persists in Hindi (13.0\%-18.7\%) and Turkish (20.5\%-22.4\%).

\begin{table*}[tp]
  \centering
  \small
  \setlength{\tabcolsep}{4.5pt}
  \begin{tabular}{lcrrrrrrrrc}
    \hline
    & \multicolumn{2}{c}{\textbf{Overall Acc}} & \multicolumn{3}{c}{\textbf{Uncued SLB $L$ (All)}} & \multicolumn{4}{c}{\textbf{Uncued SLB $L$ LCR}} & \textbf{Plu.\ EN} \\
    \textbf{Model} & \textbf{$L$ / EN} & \textbf{Gap} & \textbf{LCR} & \textbf{OER} & \textbf{Share} & \textbf{DE} & \textbf{FR} & \textbf{HI} & \textbf{TR} & \textbf{Acc / LCR} \\
    \hline
    GPT-5.6-sol       & 87.7 / 87.1 & $-0.6$  & 11.1 & 6.7  & 62.5 & 2.6  & 4.0  & 16.3 & 22.4 & 38.2 / 36.7 \\
    GPT-5.4-mini      & 81.7 / 83.9 & $+2.1$  & 14.4 & 13.2 & 52.2 & 16.0 & 6.0  & 12.2 & 22.4 & 43.5 / 30.9 \\
    GPT-5.4-nano      & 66.4 / 74.3 & $+7.9$  & 23.2 & 28.5 & 44.9 & 19.2 & 33.3 & 13.0 & 25.6 & 44.9 / 27.1 \\
    GPT-5             & 87.4 / 86.4 & $-1.1$  & 12.3 & 8.0  & 60.5 & 9.6  & 5.3  & 13.0 & 21.2 & 34.8 / 36.2 \\
    GPT-5-mini        & 75.6 / 80.1 & $+4.5$  & 23.6 & 16.6 & 58.7 & 25.0 & 18.7 & 26.0 & 25.0 & 31.4 / 39.6 \\
    GPT-5-nano        & 65.2 / 76.5 & $+11.3$ & 29.9 & 27.4 & 52.2 & 34.6 & 35.3 & 15.4 & 31.4 & 44.0 / 33.8 \\
    GPT-4o            & 71.9 / 77.2 & $+5.3$  & 17.1 & 21.5 & 44.2 & 6.4  & 19.3 & 16.3 & 26.3 & 45.9 / 30.9 \\
    GPT-4o-mini       & 51.2 / 65.8 & $+14.6$ & 24.4 & 38.8 & 38.6 & 23.1 & 32.7 & 14.6 & 25.6 & 46.4 / 27.1 \\
    \hline
    GPT-OSS-120B      & 62.8 / 76.7 & $+14.0$ & 28.7 & 31.6 & 47.6 & 34.0 & 36.0 & 8.1  & 32.7 & 58.5 / 26.1 \\
    Gemma-4-31B-IT    & 67.6 / 72.0 & $+4.4$  & 19.7 & 25.5 & 43.6 & 19.2 & 29.3 & 7.3  & 20.5 & 50.7 / 22.7 \\
    Llama-4-Maverick  & 62.5 / 70.6 & $+8.2$  & 17.9 & 29.6 & 37.8 & 10.9 & 24.0 & 15.4 & 21.2 & 44.4 / 27.1 \\
    Mistral-Nemo      & 34.2 / 51.3 & $+17.1$ & 21.2 & 63.9 & 24.9 & 21.8 & 22.7 & 7.3  & 30.1 & 45.4 / 25.6 \\
    DeepSeek-V4-Flash & 76.4 / 77.1 & $+0.8$  & 15.9 & 18.3 & 46.5 & 19.2 & 17.3 & 11.4 & 14.7 & 44.4 / 31.9 \\
    Qwen3.6-Plus      & 81.5 / 82.9 & $+1.4$  & 14.7 & 13.8 & 51.5 & 12.2 & 8.0  & 18.7 & 20.5 & 47.8 / 27.1 \\
    \hline
  \end{tabular}
  \caption{Extended per-model results on unique divergent facts (\%), backing Figure~\ref{fig:scaling}.}
  \label{tab:app-results-models}
\end{table*}

\subsection{Category-Level and Category-Matched Robustness} \label{app:cat-robustness}
Table~\ref{tab:app-categories} reports 6-cell accuracy and LCR across all eight semantic domains (top) and on the category-matched, strictly language-bound subset shared across all four languages (Animals, Localization, and Proverbs, excluding Movies, False Friends, and mixed-regime Medical, bottom). Uncued anglocentric substitution occurs in every strictly language-bound category, not only Movies, and every directional effect holds across all four languages individually when item composition is matched.

\begin{table*}[tp]
  \centering
  \small
  \setlength{\tabcolsep}{4.5pt}
  \begin{tabular}{lrcccccc}
    \hline
    \textbf{Subset / Category} & \textbf{$n$} & \textbf{$L$ (none)} & \textbf{EN (none)} & \textbf{$L$ (cue $L$)} & \textbf{EN (cue EN)} & \textbf{$L$ (cue EN)} & \textbf{EN (cue $L$)} \\
    \hline
    \multicolumn{8}{l}{\emph{Per-Category Breakdown Across All Four Languages}} \\
    \hline
    Movies       & 40 & 44.4 / 49.9 & 96.5 / 0.4  & 68.8 / 13.9 & 96.5 / 0.4 & 96.4 / 1.1  & 65.7 / 19.8 \\
    False Friend &  9 & 54.2 / 21.4 & 86.0 / 1.9  & 59.5 / 17.5 & 85.2 / 0.8 & 75.1 / 12.4 & 46.0 / 27.5 \\
    Localization & 26 & 60.0 / 15.3 & 93.2 / 0.0  & 70.1 / 4.2  & 90.1 / 0.0 & 83.9 / 0.5  & 71.8 / 4.5  \\
    Proverb      & 69 & 50.3 / 13.6 & 76.2 / 6.5  & 52.8 / 11.1 & 77.8 / 6.0 & 67.6 / 8.3  & 46.6 / 16.5 \\
    Animals      & 27 & 63.6 / 5.5  & 89.5 / 0.0  & 71.4 / 1.6  & 90.7 / 0.0 & 83.2 / 2.3  & 69.9 / 4.3  \\
    Medical$^*$ & 45 & 69.3 / 5.6 & 78.1 / 2.8 & 72.6 / 2.9 & 81.2 / 1.4 & 71.0 / 4.7  & 75.0 / 2.9  \\
    Convention   & 26 & 79.0 / 9.6  & 48.5 / 28.3 & 88.1 / 3.1  & 77.7 / 5.8 & 78.4 / 8.9  & 86.6 / 0.9  \\
    Units        & 22 & 88.1 / 2.7  & 23.5 / 59.4 & 91.1 / 0.2  & 94.7 / 1.7 & 80.1 / 13.1 & 85.3 / 0.0  \\
    \hline
    \multicolumn{8}{l}{\emph{Category-Matched Shared SLB Subset: Animals + Localization + Proverbs }} \\
    \hline
    DE  &  25 & 65.6 / 9.1  & 74.5 / 6.7 & 71.1 / 4.2 & 72.9 / 6.1 & 65.7 / 11.4 & 63.7 / 8.2  \\
    FR  &  29 & 64.0 / 15.7 & 87.5 / 4.4 & 71.0 / 8.2 & 89.4 / 3.9 & 82.3 / 4.9  & 68.1 / 9.4  \\
    HI  &  38 & 37.8 / 13.2 & 81.6 / 1.2 & 42.4 / 9.0 & 80.7 / 1.4 & 69.9 / 2.3  & 39.5 / 14.3 \\
    TR  &  30 & 60.4 / 9.8  & 86.5 / 3.5 & 64.9 / 7.8 & 89.2 / 3.3 & 80.2 / 4.4  & 63.3 / 11.6 \\
    \textbf{All} & \textbf{122} & \textbf{55.3 / 12.1} & \textbf{82.8 / 3.6} & \textbf{60.6 / 7.5} & \textbf{83.3 / 3.4} & \textbf{74.5 / 5.3} & \textbf{57.1 / 11.2} \\
    \hline
  \end{tabular}
  \caption{Accuracy / LCR (\%) by semantic category (top) and on the category-matched strictly language-bound subset shared across all four languages (bottom). $^*$Medical spans both regimes.}
  \label{tab:app-categories}
\end{table*}

\clearpage
\subsection{Paired Transitions, Vendor Balance, and Convergence Nulls} \label{app:robustness}

\paragraph{Paired Cue Transitions (Table~\ref{tab:app-transitions}).}
Tracking the exact same \texttt{(model, fact)} pair across cue conditions via 3-run majority votes confirms the regime asymmetry. On pluricentric English, 90.7\% (263/290) of uncued SI/metric-default pairs switch directly to the US answer under a US cue. On strictly language-bound items, only 40.2\% (202/502) of uncued English-confused pairs recover under \texttt{$L$ (cue $L$)} (48.6\% under either $L$-target cue), while 36.9\% remain English-confused and 27.1\% stay confused across both explicitly $L$-cued prompt languages. Across all 2{,}730 SLB pairs, 5.5\% substitute English in both $L$-cued languages and 27.4\% are never elicited correctly in any $L$-target cell.

\begin{table}[t]
  \centering
  \footnotesize
  \setlength{\tabcolsep}{3.5pt}
  \resizebox{\columnwidth}{!}{%
  \begin{tabular}{lrrrr}
    \hline
    \textbf{Uncued $\to$ Matched Cue} & \textbf{$n$} & \textbf{$\to$Cor} & \textbf{$\to$Conf} & \textbf{$\to$OER} \\
    \hline
    SLB: Conf.\ $\to$ $L$ (cue $L$)     & 502 & 40.2 & 36.9 & 19.3 \\
    SLB: OER $\to$ $L$ (cue $L$)        & 665 & 14.6 &  3.0 & 82.0 \\
    Plu.: SI/Met.\ $\to$ EN (cue EN)    & 290 & 90.7 &  8.3 &  1.0 \\
    \hline
    \multicolumn{5}{l}{\emph{Cross-Cell Persistence}} \\
    \hline
    \multicolumn{4}{l}{Uncued conf.\ recovered (either $L$ cue)} & 48.6 \\
    \multicolumn{4}{l}{Uncued conf.\ stays conf.\ (both $L$ cues)} & 27.1 \\
    \multicolumn{4}{l}{All SLB: conf.\ in both $L$ cues} & 5.5 \\
    \multicolumn{4}{l}{All SLB: never elicited (any $L$ target)} & 27.4 \\
    \hline
  \end{tabular}%
  }
  \caption{Paired \texttt{(model, fact)} 3-run majority-vote transitions (\%) on unique facts (3.6\% of uncued SLB confusions are 3-way ties).}
  \label{tab:app-transitions}
\end{table}

\paragraph{Vendor-Balanced Sensitivity (Table~\ref{tab:app-vendor}).}
Because nine of our 14 evaluated models are from OpenAI, Table~\ref{tab:app-vendor} compares the 14-model mean against an equal-weight 6-vendor average (OpenAI, Google, Meta, Mistral, DeepSeek, Alibaba), the five non-OpenAI models alone, and the full leave-one-vendor-out (LOVO) LCR range. All directional patterns, including uncued SLB collapse, residual matched-cue collapse, cross-cultural cue asymmetry, and uncued pluricentric English defaults, remain virtually unchanged.

\begin{table}[t]
  \centering
  \footnotesize
  \setlength{\tabcolsep}{3pt}
  \resizebox{\columnwidth}{!}{%
  \begin{tabular}{lcccc}
    \hline
    \textbf{Condition} & \textbf{All 14} & \textbf{6-Vend.} & \textbf{Non-OAI} & \textbf{LOVO} \\
    \hline
    SLB $L$ (none)    & 55.9/19.6 & 52.9/18.3 & 51.9/17.9 & 17.9-20.0 \\
    SLB EN (none)     & 87.0/2.9  & 83.5/3.1  & 82.3/3.1  & 2.8-3.1   \\
    SLB $L$ (cue $L$) & 64.7/8.9  & 59.4/9.7  & 57.5/10.1 & 8.5-10.1  \\
    SLB $L$ (cue EN)  & 79.5/5.1  & 74.9/5.8  & 73.3/6.1  & 4.5-6.1   \\
    SLB EN (cue $L$)  & 61.3/12.9 & 53.9/16.1 & 51.2/17.2 & 12.3-17.2 \\
    Plu.\ EN (none)   & 44.3/30.2 & 46.0/27.7 & 46.6/26.9 & 26.9-30.8 \\
    Plu.\ EN (cue EN) & 80.4/2.7  & 79.5/3.1  & 79.1/3.3  & 2.2-3.3   \\
    \hline
  \end{tabular}%
  }
  \caption{Vendor-balanced sensitivity (Acc/LCR, \%) comparing all 14 models vs.\ equal-weight 6-vendor mean, 5 non-OpenAI models, and leave-one-vendor-out (LOVO) LCR range.}
  \label{tab:app-vendor}
\end{table}

\paragraph{Convergence Null (Table~\ref{tab:app-null}).}
To test whether models converge on the same individual facts beyond shared category difficulty and each model's overall confusion rate, we permute confusion indicators independently per model within each \texttt{(language, category)} stratum across 2{,}000 iterations. Observed pairwise correlation ($r = 0.473$, $r = 0.459$ across cross-vendor pairs), top-20\% fact concentration (64.9\%), and facts triggering majority confusion in $\ge 10/14$ models (16) all far exceed the stratified null ($p = 0.0005$).

\begin{table}[t]
  \centering
  \footnotesize
  \setlength{\tabcolsep}{3pt}
  \resizebox{\columnwidth}{!}{%
  \begin{tabular}{lccc}
    \hline
    \textbf{Metric (Uncued SLB $L$)} & \textbf{Obs.} & \textbf{Cat.\ Null [95\%]} & \textbf{$p$} \\
    \hline
    Pairwise $r$ (all / X-vend.) & 0.473 / 0.459 & 0.245 [.235, .257] & .0005 \\
    Top-20\% conf.\ share        & 64.9\%        & 53.3\% [52.4, 54.1] & .0005 \\
    Facts $\ge 10/14$ maj.\ conf. & 16            & 7.7 (max 11)       & .0005 \\
    \hline
  \end{tabular}%
  }
  \caption{Cross-model convergence across 195 unique SLB facts vs.\ 2{,}000-permutation category-stratified null (unstratified null $r=0.000$, top-20\% = 34.2\%).}
  \label{tab:app-null}
\end{table}

\clearpage
\subsection{Full Category-by-Language Breakdown} \label{app:catlang}
Table~\ref{tab:app-catlang-full} reports exact 1-decimal accuracy and opposing-gold language confusion rates (Acc / LCR, \%) for every category and language pair across all six cells of our $2 \times 3$ design, covering both prompt directions ($L$ and English) under uncued (\texttt{none}), matched-cue (\texttt{cue $L$} / \texttt{cue EN}), and mismatched-cue (\texttt{$L$ (cue EN)} / \texttt{EN (cue $L$)}) conditions on unique divergent facts (averaged across all 14 models). These full numbers back Figure~\ref{fig:catlang} and confirm both the category-level heterogeneity of uncued collapse (e.g., TR Movies 71.2\% vs.\ DE False Friends 3.2\%) and the uniform EN$\to$SI/metric reversal on Units (57.9\%-60.5\% across all four language pairs).

\begin{table*}[tp]
  \centering
  \footnotesize
  \setlength{\tabcolsep}{4.5pt}
  \renewcommand{\arraystretch}{0.96}
  \begin{tabular}{llrcccccc}
    \hline
    \textbf{Category} & \textbf{Lang.} & \textbf{$n$} & \textbf{$L$ (none)} & \textbf{EN (none)} & \textbf{$L$ (cue $L$)} & \textbf{EN (cue EN)} & \textbf{$L$ (cue EN)} & \textbf{EN (cue $L$)} \\
    \hline
    Movies        & DE           &          15 & 44.6 / 46.0 & 91.4 / 1.0 & 69.5 / 16.0 & 91.7 / 1.1 & 91.4 / 2.7 & 66.3 / 23.2 \\
                  & FR           &          13 & 61.4 / 34.6 & 99.3 / 0.0 & 78.0 / 10.8 & 98.9 / 0.0 & 99.1 / 0.2 & 75.1 / 13.9 \\
                  & TR           &          12 & 25.8 / 71.2 & 100.0 / 0.0 & 57.7 / 14.7 & 99.8 / 0.0 & 99.8 / 0.0 & 54.6 / 22.0 \\
                  & \textbf{All} & \textbf{40} & \textbf{44.4 / 49.9} & \textbf{96.5 / 0.4} & \textbf{68.8 / 13.9} & \textbf{96.5 / 0.4} & \textbf{96.4 / 1.1} & \textbf{65.7 / 19.8} \\
    \hline
    False Friend  & DE           &           3 & 58.7 / 3.2 & 96.8 / 0.0 & 59.5 / 2.4 & 97.6 / 0.0 & 84.9 / 11.1 & 41.3 / 12.7 \\
                  & FR           &           4 & 58.9 / 31.5 & 88.7 / 2.4 & 71.4 / 20.2 & 86.3 / 1.2 & 75.6 / 16.7 & 55.4 / 29.8 \\
                  & TR           &           2 & 38.1 / 28.6 & 64.3 / 3.6 & 35.7 / 34.5 & 64.3 / 1.2 & 59.5 / 6.0 & 34.5 / 45.2 \\
                  & \textbf{All} &  \textbf{9} & \textbf{54.2 / 21.4} & \textbf{86.0 / 1.9} & \textbf{59.5 / 17.5} & \textbf{85.2 / 0.8} & \textbf{75.1 / 12.4} & \textbf{46.0 / 27.5} \\
    \hline
    Localization  & DE           &           4 & 33.3 / 23.2 & 75.6 / 0.0 & 39.9 / 8.3 & 60.1 / 0.0 & 57.7 / 0.0 & 42.3 / 8.3 \\
                  & FR           &           6 & 61.9 / 23.0 & 94.8 / 0.0 & 78.2 / 4.8 & 92.1 / 0.0 & 92.9 / 0.0 & 83.7 / 1.2 \\
                  & HI           &           7 & 49.7 / 15.3 & 95.6 / 0.0 & 58.8 / 5.1 & 94.2 / 0.0 & 77.9 / 1.4 & 57.5 / 7.5 \\
                  & TR           &           9 & 78.6 / 6.6 & 98.1 / 0.0 & 87.0 / 1.3 & 98.9 / 0.0 & 94.2 / 0.5 & 88.1 / 2.6 \\
                  & \textbf{All} & \textbf{26} & \textbf{60.0 / 15.3} & \textbf{93.2 / 0.0} & \textbf{70.1 / 4.2} & \textbf{90.1 / 0.0} & \textbf{83.9 / 0.5} & \textbf{71.8 / 4.5} \\
    \hline
    Proverb       & DE           &          15 & 71.1 / 7.3 & 70.6 / 11.1 & 75.2 / 4.6 & 73.2 / 10.2 & 62.2 / 18.4 & 61.9 / 10.3 \\
                  & FR           &          17 & 60.4 / 15.0 & 81.9 / 7.6 & 64.0 / 11.2 & 85.7 / 6.6 & 74.1 / 7.8 & 57.1 / 14.3 \\
                  & HI           &          22 & 28.7 / 15.6 & 74.1 / 2.1 & 31.2 / 13.1 & 73.1 / 2.4 & 65.8 / 1.9 & 29.7 / 19.2 \\
                  & TR           &          15 & 49.7 / 15.2 & 78.3 / 7.0 & 49.5 / 14.4 & 80.3 / 6.5 & 68.1 / 8.1 & 44.1 / 21.1 \\
                  & \textbf{All} & \textbf{69} & \textbf{50.3 / 13.6} & \textbf{76.2 / 6.5} & \textbf{52.8 / 11.1} & \textbf{77.8 / 6.0} & \textbf{67.6 / 8.3} & \textbf{46.6 / 16.5} \\
    \hline
    Animals       & DE           &           6 & 73.4 / 4.4 & 83.3 / 0.0 & 81.7 / 0.4 & 80.6 / 0.0 & 79.8 / 1.6 & 82.5 / 2.8 \\
                  & FR           &           6 & 76.2 / 10.3 & 96.0 / 0.0 & 83.7 / 3.2 & 97.2 / 0.0 & 94.8 / 1.6 & 83.3 / 4.0 \\
                  & HI           &           9 & 51.1 / 5.8 & 89.2 / 0.0 & 57.1 / 1.9 & 88.9 / 0.0 & 73.5 / 4.0 & 49.7 / 7.7 \\
                  & TR           &           6 & 59.9 / 1.2 & 89.7 / 0.0 & 70.2 / 0.8 & 96.8 / 0.0 & 89.3 / 1.2 & 74.2 / 1.2 \\
                  & \textbf{All} & \textbf{27} & \textbf{63.6 / 5.5} & \textbf{89.5 / 0.0} & \textbf{71.4 / 1.6} & \textbf{90.7 / 0.0} & \textbf{83.2 / 2.3} & \textbf{69.9 / 4.3} \\
    \hline
    Medical$^*$   & DE           &          17 & 70.2 / 1.7 & 76.8 / 0.4 & 69.9 / 1.0 & 86.0 / 0.0 & 77.7 / 2.4 & 72.5 / 1.0 \\
                  & FR           &           8 & 91.7 / 2.7 & 75.3 / 0.0 & 95.5 / 0.6 & 75.3 / 0.0 & 75.3 / 0.3 & 89.6 / 1.5 \\
                  & HI           &           9 & 56.6 / 16.1 & 78.0 / 12.4 & 64.8 / 7.7 & 87.3 / 7.1 & 77.2 / 5.8 & 77.0 / 7.4 \\
                  & TR           &          11 & 62.1 / 5.0 & 82.3 / 0.4 & 66.7 / 3.5 & 72.9 / 0.0 & 52.4 / 10.4 & 66.7 / 3.0 \\
                  & \textbf{All} & \textbf{45} & \textbf{69.3 / 5.6} & \textbf{78.1 / 2.8} & \textbf{72.6 / 2.9} & \textbf{81.2 / 1.4} & \textbf{71.0 / 4.7} & \textbf{75.0 / 2.9} \\
    \hline
    Convention    & DE           &           3 & 96.8 / 1.6 & 19.8 / 55.6 & 98.4 / 0.8 & 61.1 / 14.3 & 80.2 / 15.1 & 89.7 / 0.0 \\
                  & FR           &           6 & 72.2 / 17.5 & 51.6 / 24.6 & 87.7 / 8.7 & 74.6 / 6.3 & 76.2 / 13.1 & 76.2 / 1.6 \\
                  & HI           &          11 & 75.1 / 11.3 & 65.4 / 17.3 & 88.1 / 0.6 & 87.4 / 3.5 & 80.5 / 4.8 & 96.5 / 0.9 \\
                  & TR           &           6 & 84.1 / 2.8 & 29.0 / 38.5 & 83.3 / 3.2 & 71.0 / 5.2 & 75.8 / 9.1 & 77.4 / 0.8 \\
                  & \textbf{All} & \textbf{26} & \textbf{79.0 / 9.6} & \textbf{48.5 / 28.3} & \textbf{88.1 / 3.1} & \textbf{77.7 / 5.8} & \textbf{78.4 / 8.9} & \textbf{86.6 / 0.9} \\
    \hline
    Units         & DE           &           3 & 92.1 / 0.0 & 36.5 / 57.9 & 90.5 / 0.0 & 89.7 / 4.0 & 69.8 / 24.6 & 88.9 / 0.0 \\
                  & FR           &           6 & 82.5 / 9.5 & 26.2 / 58.3 & 96.0 / 0.8 & 97.6 / 1.6 & 88.1 / 6.0 & 89.7 / 0.0 \\
                  & HI           &           8 & 91.1 / 0.3 & 19.3 / 60.1 & 92.0 / 0.0 & 93.2 / 0.9 & 84.5 / 9.8 & 80.7 / 0.0 \\
                  & TR           &           5 & 87.6 / 0.0 & 19.0 / 60.5 & 84.3 / 0.0 & 96.7 / 1.9 & 69.5 / 20.0 & 85.2 / 0.0 \\
                  & \textbf{All} & \textbf{22} & \textbf{88.1 / 2.7} & \textbf{23.5 / 59.4} & \textbf{91.1 / 0.2} & \textbf{94.7 / 1.7} & \textbf{80.1 / 13.1} & \textbf{85.3 / 0.0} \\
    \hline
  \end{tabular}
  \caption{Complete category-by-language $2 \times 3$ results reporting Accuracy / LCR (\%) on unique divergent facts ($n$), averaged across all 14 models (other error rate $\text{OER} = 100 - \text{Acc} - \text{LCR}$). Covers both prompt directions ($L$ and EN) across uncued, matched-cue, and mismatched-cue conditions, backing Figure~\ref{fig:catlang}. $^*$Medical spans both strictly language-bound and pluricentric items, while Hindi omits Movies and False Friend.}
  \label{tab:app-catlang-full}
\end{table*}

\end{document}